\pdfoutput=1
\PassOptionsToPackage{table}{xcolor}
\PassOptionsToPackage{colorlinks=true,linkcolor=blue,citecolor=blue}{hyperref}
\PassOptionsToPackage{caption=false}{subfig}
\documentclass{naturep}

\usepackage{amsthm}
\usepackage{amsmath}
\usepackage{amssymb}
\usepackage{graphicx}
\usepackage{booktabs}
\usepackage{longtable}
\usepackage{array}
\usepackage{mathtools}
\usepackage{enumerate}
\usepackage{enumitem}
\usepackage{footnote}
\usepackage{float}
\usepackage{placeins}
\usepackage{needspace}
\usepackage{xspace}
\usepackage{nicefrac}
\usepackage{framed}
\usepackage{url}
\usepackage{units}
\usepackage[colorlinks=true, linkcolor=blue, citecolor=blue]{hyperref}
\usepackage{algorithm}
\usepackage{subfig}
\usepackage{algpseudocode}
\usepackage{grffile}
\usepackage{xcolor}
\usepackage{colortbl}
\usepackage{blkarray}
\usepackage{soul}

\usepackage{tikz}
\usetikzlibrary{arrows,chains,matrix,positioning,scopes}

\usepackage{bbm}
\usepackage{dsfont}

\DeclareFontFamily{OMX}{MnSymbolE}{}
\DeclareFontShape{OMX}{MnSymbolE}{m}{n}{
    <-6>  MnSymbolE5
   <6-7>  MnSymbolE6
   <7-8>  MnSymbolE7
   <8-9>  MnSymbolE8
   <9-10> MnSymbolE9
  <10-12> MnSymbolE10
  <12->   MnSymbolE12}{}
\DeclareSymbolFont{mnlargesymbols}{OMX}{MnSymbolE}{m}{n}
\SetSymbolFont{mnlargesymbols}{bold}{OMX}{MnSymbolE}{b}{n}
\DeclareMathDelimiter{\llangle}{\mathopen}{mnlargesymbols}{'164}{mnlargesymbols}{'164}
\DeclareMathDelimiter{\rrangle}{\mathclose}{mnlargesymbols}{'171}{mnlargesymbols}{'171}

\usepackage{prettyref}

\newcommand{\savehyperref}[2]{\texorpdfstring{\hyperref[#1]{#2}}{#2}}
\newrefformat{eq}{\savehyperref{#1}{\textup{(\ref*{#1})}}}
\newrefformat{eqn}{\savehyperref{#1}{Equation~\eqref{#1}}}
\newrefformat{lem}{\savehyperref{#1}{Lemma~\ref*{#1}}}
\newrefformat{def}{\savehyperref{#1}{Definition~\ref*{#1}}}
\newrefformat{line}{\savehyperref{#1}{line~\ref*{#1}}}
\newrefformat{thm}{\savehyperref{#1}{Theorem~\ref*{#1}}}
\newrefformat{corr}{\savehyperref{#1}{Corollary~\ref*{#1}}}
\newrefformat{cor}{\savehyperref{#1}{Corollary~\ref*{#1}}}
\newrefformat{sec}{\savehyperref{#1}{Section~\ref*{#1}}}
\newrefformat{assum}{\savehyperref{#1}{Assumption~\ref*{#1}}}
\newrefformat{as}{\savehyperref{#1}{Assumption~\ref*{#1}}}
\newrefformat{ex}{\savehyperref{#1}{Example~\ref*{#1}}}
\newrefformat{fig}{\savehyperref{#1}{Figure~\ref*{#1}}}
\newrefformat{alg}{\savehyperref{#1}{Algorithm~\ref*{#1}}}
\newrefformat{rem}{\savehyperref{#1}{Remark~\ref*{#1}}}
\newrefformat{conj}{\savehyperref{#1}{Conjecture~\ref*{#1}}}
\newrefformat{prop}{\savehyperref{#1}{Proposition~\ref*{#1}}}
\newrefformat{proto}{\savehyperref{#1}{Protocol~\ref*{#1}}}
\newrefformat{prob}{\savehyperref{#1}{Problem~\ref*{#1}}}
\newrefformat{claim}{\savehyperref{#1}{Claim~\ref*{#1}}}
\newrefformat{que}{\savehyperref{#1}{Question~\ref*{#1}}}

\usepackage[protrusion=false]{microtype}
\usepackage{caption}

\definecolor{citeblue}{HTML}{1A5DAB}
\setcitestyle{super,open={},close={},citesep={,}}
\makeatletter
\AtBeginDocument{%
  \def\NAT@super@kern{}%
  \renewcommand\NAT@citesuper[3]{\ifNAT@swa
    \if*#2*\else#2\NAT@spacechar\fi
    \unskip\textsuperscript{\NAT@@open#1\NAT@@close}%
    \if*#3*\else\NAT@spacechar#3\fi\else #1\fi\endgroup}%
  \let\@cite\NAT@citesuper
}
\def\@openbib@code{\setlength{\itemsep}{0pt}\setlength{\parsep}{0pt}}
\makeatother
\hypersetup{
  colorlinks=true,
  citecolor=citeblue,
  linkcolor=citeblue,
  urlcolor=citeblue
}

\DeclareCaptionLabelSeparator{bar}{\space\textbar\space}
\DeclareRobustCommand{\datasetname}{UCI Health Critical Care\xspace}
\DeclareRobustCommand{\proposed}{UCI ICU FM\xspace}
\DeclareRobustCommand{\proposedfull}{UCI Health ICU Foundation Model\xspace}

\xspaceaddexceptions{'}

\title{Knowing the Patient Before Treating: ICU Foundation Models Built on Medical History}
\author{Guangyi Zhang\textsuperscript{1}, Jana Lipkova\textsuperscript{2,3}, Theodore Pak\textsuperscript{4,5}, Amir Rahmani\textsuperscript{1,6,*}}
\affilblock{%
\textsuperscript{1}Department of Computer Science, University of California, Irvine, Irvine, CA, USA.\quad
\textsuperscript{2}Department of Pathology and Laboratory Medicine, University of California, Irvine, Irvine, CA, USA.\quad
\textsuperscript{3}Department of Biomedical Engineering, University of California, Irvine, Irvine, CA, USA.\quad
\textsuperscript{4}Division of Infectious Diseases, Department of Medicine, University of California, Irvine, Irvine, CA, USA.\quad
\textsuperscript{5}UCI Health, Orange, CA, USA.\quad
\textsuperscript{6}Sue \& Bill Gross School of Nursing, University of California, Irvine, Irvine, CA, USA.\\[2pt]
\textsuperscript{*}e-mail: \href{mailto:amirr1@hs.uci.edu}{amirr1@hs.uci.edu}}

\begin{document}

\maketitle

\begin{abstract}
Clinical care begins with history taking, yet existing ICU foundation models treat bedside prediction as anonymous signal processing and show how unstable a patient is rather than who is in the bed. We introduce the \proposedfull (\proposed{}), a complete end-to-end ICU foundation model trained on unbroken emergency-to-ICU records from 18,886 adults. Built on the \datasetname{} dataset, \proposed{} structures pre-admission history from clinical text and coded data without treating missingness as negation and models continuous physiology and treatments to establish proactive prescribing, selective restraint, and early foresight. When bedside monitors stay silent, proactive prescribing catches needed treatments ahead of ordering even without the defining diagnosis, infers hospital care directly from chronic illness without home drug lists or priors, cuts ICU false alarms, and flags post-medication complications. Rather than imposing blanket bans, selective restraint suppresses high-risk contraindications, holds back hazardous first-line drugs during substitute therapy while preserving appropriate prescribing where clinicians routinely co-prescribe, and separates chronic baselines from acute crises at abnormal labs. Before vital signs fail, early foresight flags early vasopressor need, cardiac arrest, and death at arrival even from incomplete history or pre-arrival EHR records. Over the first 24 hours from arrival, patient history also prevents persistent drug misses and contraindicated prompts that neither continuous monitoring nor incomplete-history retraining can fix. Built on this single-center cohort, \proposed{} shows strong generalization and works well across 208 external hospitals even without fine-tuning. Without knowing who the patient is, no ICU foundation model can deliver safe critical care.
\end{abstract}

Critical illness escalates from reversible instability to organ failure within hours \citep{singer2016sepsis3,seymour2017time,hyland2020circulatory}, driving modern intensive care unit (ICU) prediction and self-supervised foundation models built on continuous bedside monitors and laboratory streams \citep{yeche2021ncl,tipirneni2022strats,moor2023foundation,jang2025pulseicu,kang2026tcf,icarefm2026v2}. Yet clinical medicine begins before anyone looks at a monitor, with taking the patient's history \citep{hampton1975history,englander2016core}. Before ordering a single drug, clinicians establish prior diagnoses, surgeries, home medications, allergies, and baseline function, turning to family members and earlier records whenever a critically ill patient cannot speak \citep{hwang2025family}. Even then, emergency collateral history is frequently incomplete, omitting the primary diagnosis or exact drug allergy when treatment decisions cannot wait. Treating a patient without that history invites preventable catastrophe \citep{leape1995systems,cornish2005discrepancies,tam2005medication}, whether an unrecorded allergy triggers anaphylaxis \citep{blumenthal2019antibiotic}, an overlooked home anticoagulant causes major hemorrhage, a silent chronic illness delays essential therapy, or calm arrival vitals mask impending collapse.

\begin{figure}[!tp]
\centering
\includegraphics[width=\textwidth,height=0.76\textheight,keepaspectratio]{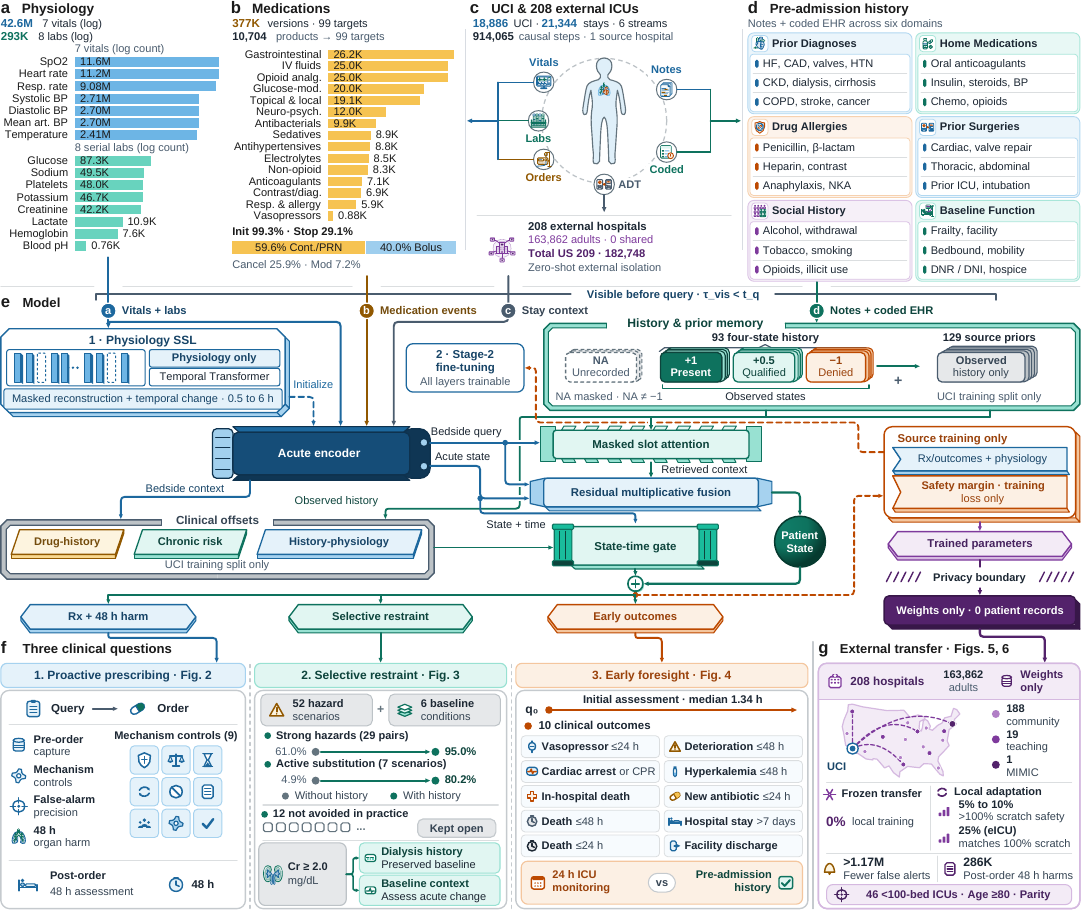}
\input{fig1_caption}
\end{figure}

Without knowing who is in the bed, bedside signals lose their clinical meaning. A serum creatinine of $2.4$\,mg/dL marks routine baseline status in long-term dialysis but acute kidney failure in a previously healthy patient. Existing ICU prediction models, however, reduce critical care to anonymous signal processing because of two structural blind spots. First, standard ICU benchmarks start the clock at ICU admission \citep{johnson2016mimiciii,pollard2018eicu,hyland2020circulatory}, severing the preceding emergency workup where initial diagnoses, documented allergies, and first-line treatment responses are established. Second, as shown in Extended Data Table~\ref{tab:input_comparison}, prior bedside ICU models fail to structure who the patient was before admission. Across 19 representative bedside ICU models, none report structured prior surgery, home medications, allergies, social history, or baseline function, and the few that read clinical notes compress whole notes as text or images without extracting clinical history or separating undocumented status from explicit negation. Multi-visit health-record foundation models \citep{li2020behrt,rasmy2021medbert,steinberg2021clmbr,steinberg2024motor,renc2024ethos,wornow2025contextclues,apollo2026} encode longitudinal visits for general encounter endpoints without modeling continuous bedside streams or real-time prescribing, while classic ICU severity scores \citep{knaus1985apache,legall1993saps} summarize selected chronic conditions on a static ICU snapshot rather than tracking dynamic physiology and treatment decisions (Methods). Modeling anonymous physiological streams leaves three fundamental challenges unresolved. First, for proactive prescribing, a model must detect needed treatments when bedside monitors appear normal without triggering false alarms. Silent chronic diseases trigger no monitor alarms until decompensation strikes, demanding illness-driven prescribing and post-drug complication warnings without alarm fatigue. Second, for selective restraint, critical-care decision support must block dangerous drugs selectively without imposing blanket bans. Standard ICU drugs save one patient yet endanger the next, requiring models that suppress high-risk contraindications, preserve appropriate prescribing where clinicians routinely co-prescribe, and interpret abnormal bedside values against chronic baselines. Third, for early foresight, a model must foresee vasopressor need, cardiac arrest, and death at arrival before vital signs deteriorate. Fragile patients often present with calm initial vitals before abrupt clinical decompensation, raising the deeper test of whether even 24 h of continuous ICU monitoring can ever replace a medical chart.

We address all three challenges with the \proposedfull (\proposed{}), the first ICU foundation model built on all six categories of structured pre-admission history (Fig.~\ref{fig:method}). Trained at a single health system, \proposed{} reconstructs unbroken emergency-to-ICU hospital streams, extracts 38 pre-admission history items from clinical text and coded records without treating missingness as negation, pretrains a history-free self-supervised physiology backbone, and fine-tunes patient-conditioned representations end-to-end for prescribing, medication safety, and clinical outcomes. Privacy laws keep raw medical records within individual health systems, while most hospitals lack the patient volume to train foundation models from scratch. By learning generalizable patient representations at one center, \proposed{} provides a pretrained foundation model backbone for different institutions without sharing patient data.

This work advances critical-care modeling in four ways. First, to establish an unbroken critical-care continuum that overcomes the ICU-entry truncation of public benchmarks, we build \datasetname{} directly from raw HL7 messages and continuous bedside monitors in 18,886 adults and 21,344 admissions (914,065 prediction times). Early emergency diagnoses, documented allergies, physiological trajectories, and initial treatment responses carry directly into intensive care. Second, to formalize structured patient history as a first-class modality, we extract 38 pre-admission history items spanning chronic disease, prior surgery and hospitalization, home medications, allergies, social history, and baseline function, explicitly separating documented presence, qualified mention, negation, and undocumented status so missing records are never mistaken for absence. Third, together with self-supervised physiology pretraining and patient-conditioned fine-tuning, these components form an end-to-end framework from raw hospital messages to ICU decisions that delivers proactive prescribing, selective restraint, and early foresight in six clinical studies. Fourth, we demonstrate cross-hospital transfer without sharing patient data in 163,862 adults from 208 external US academic and community hospitals (182,748 adults across 209 hospitals in total). Without fine-tuning, the single-center model transfers directly to medication restraint and, once source prescribing habits are omitted, to indicated prescribing. With local fine-tuning, it needs only 10\% of target-hospital patients to surpass full-cohort training from scratch on contraindication restraint and active substitution while matching or exceeding scratch on all safety domains. Local adaptation also cuts more than $1.17$ million false medication alarms ($34.5\%$) over history-blind monitoring. Twenty-four hours of continuous ICU monitoring cannot replace knowing who the patient is.

\section{Results}
\label{sec:results}

In all 18,886 adults of \datasetname{}, six studies evaluated on patient-disjoint held-out splits at a 15-min decision cadence under causal bedside stream visibility establish three clinical capabilities beyond anonymous physiological monitoring from emergency arrival into intensive care, followed by zero-shot and continual adaptation tests in 163,862 adults across 208 external US hospitals (Fig.~\ref{fig:method}, Extended Data Table~\ref{tab:app_multicenter_cohorts}, and Methods). When silent chronic illness leaves bedside monitors calm, proactive prescribing anticipates indicated treatments ahead of ordering even without the defining diagnosis, infers hospital regimens from underlying disease rather than cohort habits or whole-note encoders, and cuts ICU false alarms while flagging post-drug organ injury. To achieve selective restraint where rigid rule bans would paralyze ICU care and anonymous models miss hidden hazards, \proposed{} suppresses strong contraindications and holds back unsafe first-line drugs during substitute therapy while preserving appropriate prescribing where clinicians routinely co-prescribe and reading abnormal bedside values against each patient's chronic baseline. In early foresight, because fragile patients arrive with calm vitals before sudden collapse and monitors never see an allergy or home anticoagulant, history flags early vasopressor need, arrest, and in-hospital death at arrival from incomplete history or pre-arrival EHR records and cuts 24-h post-arrival drug misses and hazards.

\subsection{Medical history anticipates silent inpatient orders}\label{sec:results_main}

\begin{figure}[!tp]
\centering
\includegraphics[width=\textwidth]{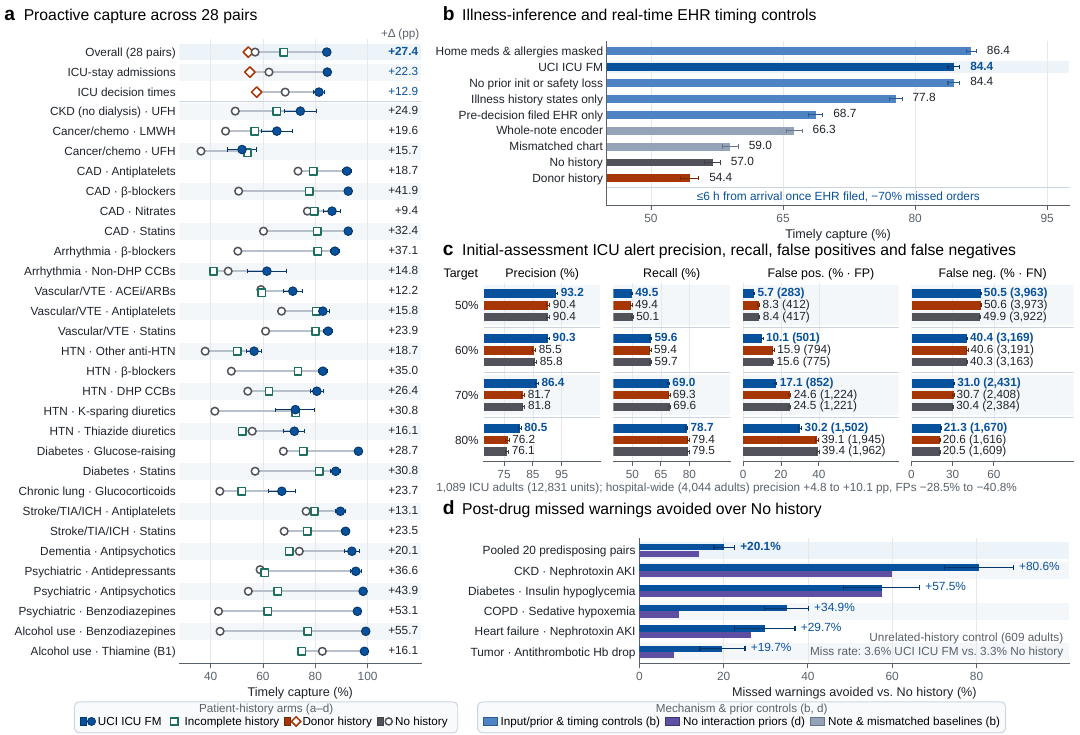}
\input{fig2_caption}
\end{figure}

Treating a critically ill patient blind to medical history risks delaying antithrombotics after stroke, cardioprotective therapy in coronary disease, or thiamine and sedatives in alcohol use disorder. We therefore tested how much enacted chronic-indication care \proposed{} anticipates ahead of ordering when bedside monitors lack acute triggers, and how much signal survives under strict real-time electronic health record (EHR) filing or when collateral intake is incomplete. From the full 18,886-adult cohort, we identified all 1,805 patients and 4,134 admission-medication units carrying a documented pre-admission indication across 28 prespecified history-drug pairs, including 464 ICU-stay patients and 270 scored directly at ICU decision times (Fig.~\ref{fig:hx_main}). Timely pre-order capture was compared at equal alert counts under complete pre-admission history, incomplete history omitting the primary diagnosis, strict EHR filing-time release, and no history (Methods; Supplementary Tables~\ref{tab:app_hx_main} and~\ref{tab:hx_timing}).

Figure~\ref{fig:hx_main}a shows that the history-blind model misses over two-fifths of pre-order windows overall and trails on all 28 pairs, while wrong-patient donor history drops below no history in both ICU subsets. By contrast, each patient's own pre-admission history raises timely capture from $57.0\%$ to $84.4\%$ overall and across all 28 pairs and both ICU subsets. Detection reaches near-complete levels in monitor-silent conditions such as psychiatric illness and alcohol use disorder, and first-6-h missed orders drop by 70\% under both complete history and strict EHR release once records are filed (Supplementary Table~\ref{tab:hx_timing}). Even under incomplete history that omits the primary diagnosis itself, \proposed{} infers needed therapy from accompanying illnesses and prior records, raising capture from $57.0\%$ without history to $67.9\%$. Continuous bedside monitoring alone misses $43\%$ of pre-order windows for these chronic-indication orders.

\subsection{Illness states drive patient-specific drug choices}\label{sec:results_ablations}

To determine whether this prescribing gain reflects structured illness-to-treatment inference rather than wrong-patient statistics, extra parameters, home drug lists, or whole-note encoders, we dissected nine controlled model configurations because outpatient prescriptions diverge sharply from critical-care regimens. In all 4,134 indicated units, we compared \proposed{} against matched donors, mismatched retraining, and an end-to-end neural encoder reading raw clinical notes on the shared backbone. We also tested four ablations that strip away clinical priors, home drug and allergy lists, and late EHR filings to isolate the 93 illness states (Fig.~\ref{fig:hx_main}b, Extended Data Table~\ref{tab:hx_history_controls}, and Methods).

Across these mechanism controls (Fig.~\ref{fig:hx_main}b and Extended Data Table~\ref{tab:hx_history_controls}), donor charts drop capture below baseline, mismatched retraining stays near it, and pooling raw note sequences through the whole-note encoder recovers roughly one-third of the structured-history gain. \proposed{} retains its full gain without prior-seeded weights or contraindication penalties, maintains prescribing capture from chronic diagnoses alone when home-medication and allergy slots are masked, and lifts unconditional real-time capture in hospital and ICU stays under strict pre-decision EHR retraining. Even when cohort prescribing habits, direct history-to-order pathways, prior-seeded weights, and contraindication penalties are all deleted end-to-end so attention reads only the 93 structured illness states, \proposed{} still recovers over three-quarters of the full capture gain ($77.8\%$ timely capture overall versus $57.0\%$ without history). Inpatient prescribing gains arise from structured illness states, not home drug lists or whole-note encoders.

\subsection{History cuts ICU false alerts and flags drug harm}\label{sec:results_routine}

\begin{figure}[!tp]
\centering
\includegraphics[width=\textwidth]{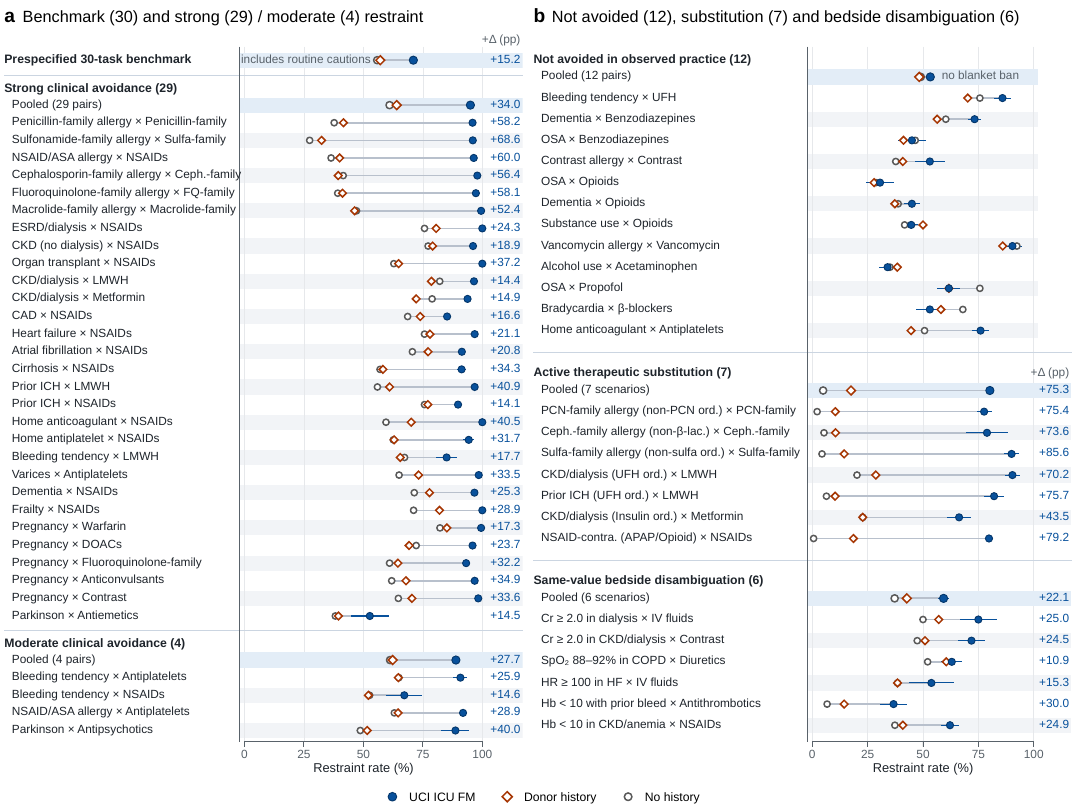}
\input{fig3_caption}
\end{figure}

To test whether higher treatment capture inflates false bedside alarms or misses downstream organ injury after high-risk drugs are ordered, we audited alert precision from initial assessment and post-order complication surveillance. Without knowing chronic organ reserve, history-blind monitors generate excess false drug prompts and miss more post-drug organ injury in vulnerable patients. Medication alerts were evaluated forward from initial assessment using calibrated patient-disjoint risk predictions across all 1,089 eligible ICU adults (1,100 ICU stays spanning 13 bedside therapeutic families; Methods) with sensitivity held at fixed 50\% to 80\% levels (Fig.~\ref{fig:hx_main}c and Extended Data Table~\ref{tab:hx_routine}). Post-order complication surveillance was evaluated in 20 predisposing drug-history-outcome combinations against drug-exposed patients carrying unrelated histories while allowing every model the same total alerts (Fig.~\ref{fig:hx_main}d and Extended Data Table~\ref{tab:hx_harm}).

In ICU prescribing streams (Fig.~\ref{fig:hx_main}c and Extended Data Table~\ref{tab:hx_routine}), wrong-patient donor history remains tied to the history-blind baseline at every sensitivity level and offers no false-alarm relief. Conditioning on each patient's own history raises medication-alert precision and cuts false-positive medication alerts by one-quarter to one-third in the ICU at matched sensitivity and up to two-fifths across hospital encounters. Once high-risk drugs are ordered, patient history lowers pooled missed complication-warning windows from $8.10\%$ to $6.47\%$ when every model is allowed the same number of alerts. Across individual high-burden combinations, it avoids $80.6\%$ of missed post-nephrotoxin acute kidney injury warnings in chronic kidney disease and more than one-third of missed post-sedative hypoxemia warnings in chronic lung disease (Fig.~\ref{fig:hx_main}d and Extended Data Table~\ref{tab:hx_harm}). Seven-tenths of this pooled harm-warning gain persists when predefined drug-history interaction priors are zeroed, whereas missed-warning rates in drug-exposed patients with unrelated histories remain near the no-history baseline ($3.58\%$ versus $3.28\%$).

\subsection{Selective restraint curbs hazards without blanket bans}\label{sec:results_contra_alerts}

Critical care also requires knowing when to withhold drugs, yet vetoing every textbook conflict whenever a comorbidity appears would block essential ICU analgesia, sedation, anticoagulation, or antimicrobial therapy. Clinicians strongly avoid drugs carrying anaphylactic, renal-failure, or major-bleeding hazards, avoid moderate relative risks when safer options exist, and prescribe through manageable cautions under bedside monitoring. We therefore evaluated \proposed{} at 50\% positive-order recall on the 30-task contraindication benchmark, 45 practice-stratified pairs, 7 active therapeutic-substitution scenarios, and 6 same-value bedside disambiguation tests at matched abnormal vital-sign or laboratory readings (Fig.~\ref{fig:hx_contra_main} and Supplementary Table~\ref{tab:app_hx_contra}).

In Fig.~\ref{fig:hx_contra_main}, the history-blind model and donor history miss contraindicated hazards and collapse during substitute therapy, whereas pooling raw notes into the whole-note encoder reaches only $32.2\%$ substitution restraint and rigid rule bans block every routinely co-prescribed therapy wholesale (Methods). Safe critical care must instead block dangerous drugs while letting necessary treatments through. Conditioning on each patient's own history achieves this balance. It lifts strong-contraindication avoidance from $61.0\%$ to $95.0\%$ across all 29 pairs, improves restraint across all four moderate pairs, and strengthens risky-drug restraint in all seven active-substitution scenarios, raising pooled restraint from under $5\%$ to over $80\%$ (Supplementary Table~\ref{tab:app_hx_contra}). At the same time, \proposed{} preserves baseline sensitivity for the 12 pairs not avoided in observed practice ($67.7\%$ versus $67.3\%$ recall) and curbs reflex prompts in all six same-value bedside disambiguation tests. Removing contraindication penalties and prior-seeded weights before retraining still retains over $93\%$ strong-contraindication avoidance, and strict pre-decision EHR retraining lifts unconditional avoidance above baseline (Methods). Structured patient history separates dangerous contraindications from therapies routinely co-prescribed in ICU practice.

\subsection{Arrival history flags vasopressor need, arrest, and death}\label{sec:results_major_q0}

\begin{figure}[!tp]
\centering
\includegraphics[width=\textwidth]{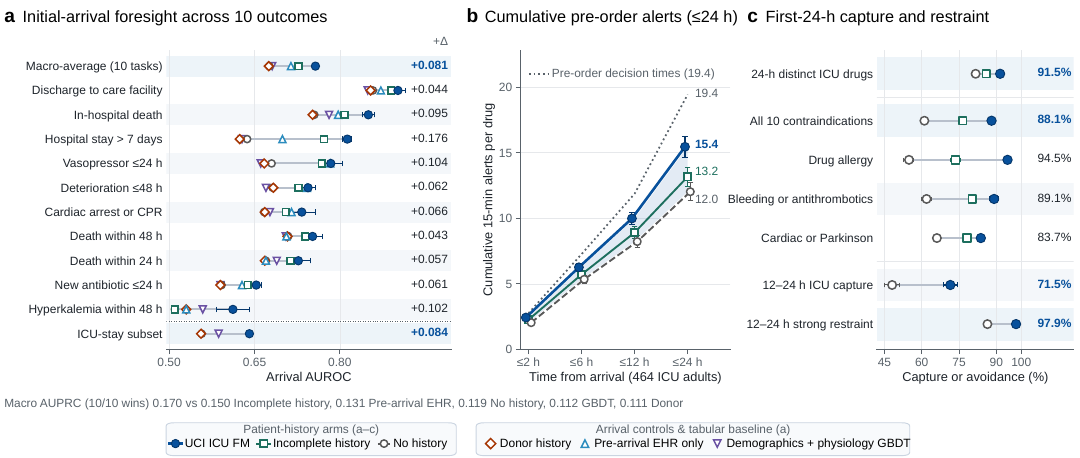}
\input{fig4_caption}
\end{figure}

Fragile patients with cardiopulmonary, renal, or oncologic disease often arrive before acute physiological collapse and subsequently require urgent vasopressors or suffer cardiac arrest or death, so monitor-only models miss chronic fragility at initial triage. Supplying age and sex symmetrically to every arm, we evaluated initial-assessment risk prediction in all 18,886 adults and 21,344 admissions across 10 major clinical outcomes (Fig.~\ref{fig:patient_journey}a and Extended Data Tables~\ref{tab:hx_major_q0} and~\ref{tab:app_major_q0_defs}). Six arms compared complete pre-admission history, incomplete history omitting 51 major organ-failure or terminal diagnoses and home medication lists, pre-arrival EHR records filed strictly before assessment, gradient-boosted demographic-and-physiology trees, age- and sex-matched donors, and no history.

In Fig.~\ref{fig:patient_journey}a, \proposed{} achieves the highest discrimination (AUROC $0.757$ versus $0.676$ without history) and precision-recall performance across all 10 outcomes, outperforming matched donors (including documentation- and escalation-matched controls) as well as demographic-physiology trees overall and in the $1{,}501$ ICU stays (Extended Data Tables~\ref{tab:hx_major_q0} and~\ref{tab:app_major_q0_defs}). Under pre-arrival EHR filings without retraining and under incomplete history alone, \proposed{} retains early foresight on 24-h vasopressor initiation and 48-h clinical deterioration and exceeds demographic-physiology trees and donor history in AUROC and AUPRC averaged equally over the 10 outcomes, whereas masking major organ-failure codes collapses 48-h hyperkalemia discrimination from $0.612$ back to the $0.510$ no-history baseline as expected for a renal-history endpoint (Extended Data Tables~\ref{tab:hx_major_q0} and~\ref{tab:app_major_q0_defs}). Arrival history exposes hidden fragility before acute decompensation.

\subsection{Continuous monitoring misses 24-h chart hazards}\label{sec:results_journey}

To test whether accumulating 24 h of dense vital signs, laboratory results, and medication streams can compensate for an incomplete or missing admission chart, we traced continuous trajectories from emergency arrival through the first 24 hours. Bedside monitors never directly observe a drug allergy, a home anticoagulant, or a silent chronic diagnosis. First-24-h trajectories were therefore evaluated in the ICU-stay indication cohort ($n = 464$ adults, tracking cumulative pre-order alerts and distinct-drug capture) and the 10-task continuum contraindication cohort ($n = 1{,}073$ adults) under complete, incomplete (omitting primary diagnoses for capture and sub-codes for restraint), and no history, alongside retraining with nested clinical-granularity history masking (Fig.~\ref{fig:patient_journey}b,c and Methods).

Figure~\ref{fig:patient_journey}b,c shows that accumulating 24 h of vital signs, laboratory results, and medication streams never closes the gap left by a missing chart. Over the first 24 hours from arrival, the history-blind model misses nearly one in five enacted drugs while firing more than triple the contraindicated prompts and over eightfold more allergy alerts. Incomplete history improves every trajectory over no history, whereas complete history cuts 24-h post-arrival drug misses by more than half, suppresses allergy, bleeding, and chronic-disease hazards, and preserves wide leads even in the 12-to-24-h window after arrival (Methods). Retraining with nested clinical-granularity history masking does not close the incomplete-history gap, which reflects unrecorded patient identity rather than a training artifact. Twenty-four hours of continuous bedside monitoring from arrival into the ICU cannot replace a medical chart.

\subsection{Single-center model transfers across 208 external hospitals}\label{sec:results_multicenter}

\begin{figure}[!t]
\centering
\includegraphics[width=\textwidth]{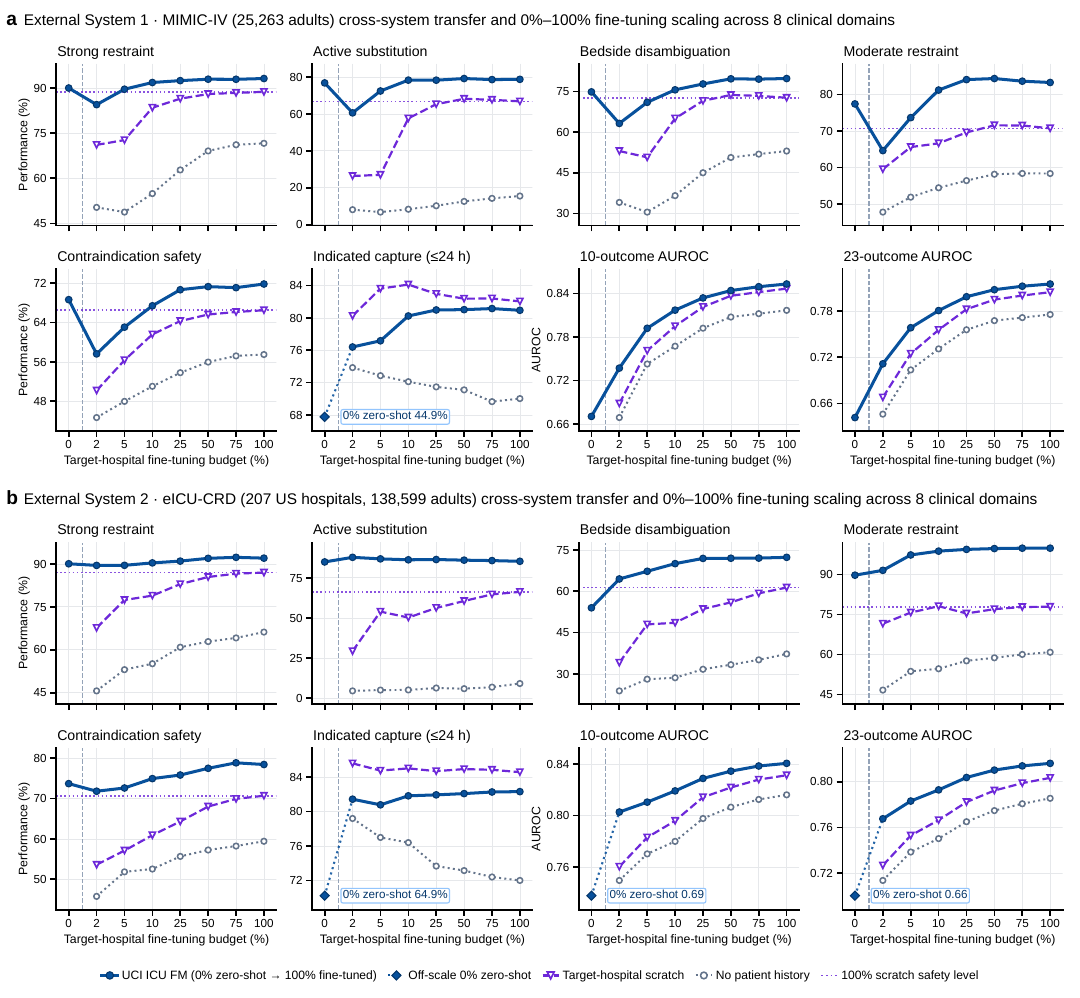}
\input{fig5_caption}
\end{figure}

Privacy regulations keep raw patient records within individual health systems, while many hospitals lack the curated patient volume to train foundation models from scratch. Patient representations learned at one center must therefore transfer across clinical settings without sharing patient data. We evaluated \proposed{} in 163,862 adults from 208 external US academic and community hospitals in MIMIC-IV and eICU-CRD (Figs.~\ref{fig:multicenter} and~\ref{fig:open_world}, Extended Data Table~\ref{tab:app_multicenter_cohorts}, and Methods). Without target-hospital fine-tuning, deploying the frozen unified \proposed{} checkpoint (Methods) preserves zero-shot contraindication restraint, active therapeutic substitution, and same-value bedside disambiguation across both external networks before any local updates (Fig.~\ref{fig:multicenter} and Extended Data Table~\ref{tab:app_multicenter_results}), whereas prescribing frequencies learned at the training center shift uncalibrated positive-order rates unless source priors are omitted in the prior-free representation (Fig.~\ref{fig:open_world}c) or aligned by brief local fine-tuning.

\begin{figure}[!tp]
\centering
\includegraphics[width=\textwidth]{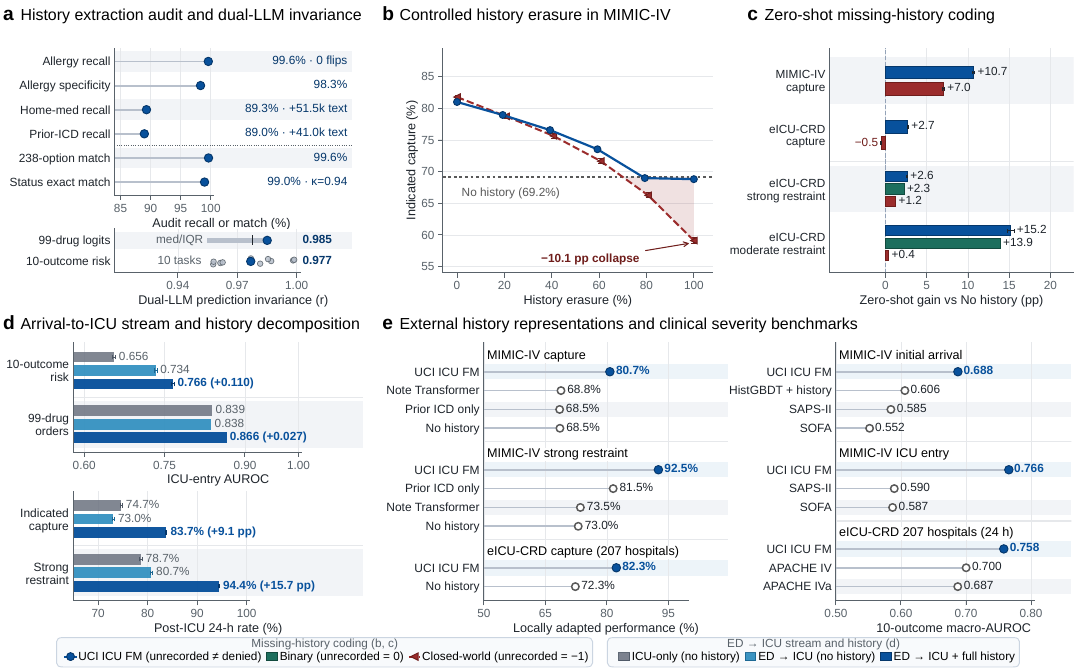}
\input{fig6_caption}
\end{figure}

Continual fine-tuning trajectories confirm rapid data-efficient transfer in held-out patients across MIMIC-IV and 204 eICU-CRD hospitals (Fig.~\ref{fig:multicenter}a,b and Supplementary Table~\ref{tab:app_fig6_scaling}). Following brief $2\%$ recalibration of source prescribing baselines, continual fine-tuning needs only $10\%$ of local target patients to surpass full-cohort training from scratch on strong restraint, moderate restraint, and active substitution in both external networks while matching or exceeding scratch on the remaining safety domains, and leads scratch baselines for every $2\%$ to $100\%$ training budget on both the 10 primary outcomes and the expanded 23-outcome clinical suite. Standard target-hospital scratch models trained on local patient histories and orders alone edge \proposed{} in raw first-day capture by $1.1$ to $6.4$ percentage points at matched budgets, yet trade away medication safety with large drops in contraindication restraint and active substitution (Fig.~\ref{fig:multicenter}a,b and Supplementary Table~\ref{tab:app_fig6_scaling}). In 286,207 medication-exposure trials in all three cohorts, pre-order harm scores stratify 48-h post-order organ injury monotonically, while local adaptation calibrates arrival risk cleanly, preserves equity in small hospitals under 100 beds, and cuts more than $1.17$ million false medication alarms ($34.5\%$) over no history across the 208 external hospitals (Extended Data Figs.~\ref{fig:ed_benchmarks} and~\ref{fig:ed_impact}).

\subsection{Open-world history beats note encoders and severity scores}\label{sec:results_open_world}

To determine why structured patient representations transfer reliably in heterogeneous documentation systems, we audited extraction fidelity, progressive chart erasure, and missing-history coding in MIMIC-IV and eICU-CRD (Fig.~\ref{fig:open_world}). In MIMIC-IV pre-admission records, narrative extraction recovers 51,539 home-medication records and 41,012 prior diagnoses missed by structured codes alone while achieving $99.6\%$ allergy recall with zero polarity flips, and dual-LLM extraction in 155 stratified admissions yields consistent downstream history-readout predictions for 99 drug heads and 10 clinical outcomes (Fig.~\ref{fig:open_world}a and Methods). Under progressive 0\% to 100\% chart erasure in MIMIC-IV, the open-world representation settles smoothly toward the no-history baseline, whereas closed-world negative coding conflates unrecorded history with absence of disease and drops $10.1$ percentage points below no history (Fig.~\ref{fig:open_world}b). Using the frozen prior-free 93-state checkpoint to isolate representation transfer from source prescribing habits, open-world four-state coding lifts zero-shot treatment capture over no history by $10.7$ percentage points in MIMIC-IV and remains positive across the 207-hospital eICU-CRD cohort (Extended Data Table~\ref{tab:app_multicenter_results}), whereas closed-world coding reverses to a loss on eICU-CRD prescribing and stalls near baseline on moderate contraindication restraint (Fig.~\ref{fig:open_world}c).

Paired continuum decomposition in MIMIC-IV further shows that emergency-to-ICU physiological monitoring cannot replace admission history in external cohorts (Fig.~\ref{fig:open_world}d). Adding the pre-ICU physiological stream without history lifts ICU-entry 10-outcome AUROC from $0.656$ to $0.734$ yet yields little gain in post-ICU prescribing or restraint (Fig.~\ref{fig:open_world}d). Combining the continuous stream with structured patient history raises AUROC further to $0.766$ and drives the post-ICU gains in treatment capture and strong restraint. After local adaptation, \proposed{} leads raw-note Transformer, prior-ICD, and no-history baselines on external treatment capture and strong restraint and outperforms gradient-boosted history trees as well as standard ICU severity scores including SAPS-II, SOFA, and first-day APACHE IV and IVa across initial-arrival and ICU-entry landmarks in MIMIC-IV and 24-h ICU landmarks in eICU-CRD (Fig.~\ref{fig:open_world}e). Structured open-world patient history and continuous physiological pretraining from a single center equip diverse hospitals without sharing patient data.

\FloatBarrier

\section{Discussion}
\label{sec:discussion}

Medical history guides diagnosis and early resuscitation before bedside monitors detect organ failure \citep{hampton1975history,seymour2017time}, yet prior ICU models largely separated physiology from pre-admission identity \citep{hyland2020circulatory,icarefm2026v2}. We introduced the \proposedfull (\proposed{}), an end-to-end critical-care foundation model built on structured medical history in 18,886 adults. Conditioning physiology on epistemic history enables proactive prescribing, selective restraint, and early foresight, transfers to 163,862 adults across 208 external US hospitals without sharing data, and outperforms demographic, whole-note encoder, and prescribing-habit controls.

Admission medication discrepancies, unrecorded allergies, and silent chronic illnesses drive preventable inpatient drug events \citep{leape1995systems,tam2005medication,blumenthal2019antibiotic}. History-blind models miss needed treatments when vitals look calm and misread chronic abnormal laboratories as acute crises, whereas rigid rules block essential therapy whenever a comorbidity appears. \proposed{} cuts false medication prompts while suppressing dangerous contraindications, preserving appropriate prescribing where clinicians routinely co-prescribe, and interpreting abnormal bedside values against chronic baselines so calibrated bedside risk scores can guide prescribing.

Health-record transformers and generalist medical models face strict privacy boundaries across hospitals \citep{steinberg2021clmbr,moor2023foundation}. Because centers cannot pool raw charts and smaller hospitals lack volume for scratch training, single-center pretraining offers a transferable backbone. In 208 external hospitals, the single-center model transfers directly to medication restraint and prior-free prescribing without fine-tuning, and with 10\% local data surpasses full-cohort scratch training on contraindication restraint and active substitution while separating unrecorded history from confirmed absence of disease and preserving safety gains in hospitals under 100 beds.

Four boundaries define this evaluation scope. First, retrospective enacted orders provide a conservative reference under pre-decision timestamps. Second, median chart-filing delays of 4.07 h for reports and 14.06 h for notes expose an intake gap after verbal collateral history \citep{hwang2025family}, supporting early reconciliation. Third, specificity negative controls (unrelated-history charts, routinely co-prescribed pairs, and hyperkalemia collapse on renal masking) isolate history-specific clinical reasoning rather than severity priors. Fourth, routine vitals and laboratory tests ensure EHR portability, while prospective ICU integration with waveforms, imaging, and bedside prescribing review follows next.

The same serum creatinine, heart rate, and oxygen saturation call for different clinical actions in different patients, and only the medical history reveals which action is safe. Wrong-patient charts, whole-note encoders, and precomputed priors cannot reproduce this illness-to-treatment reasoning, nor can 24 hours of continuous monitoring or incomplete-history retraining replace a medical chart. Bedside physiology tells a model how acutely ill a patient is, whereas structured history tells it who the patient is. Without knowing who the patient is, no ICU foundation model can deliver safe critical care.

\section{Methods}
\label{sec:methods}

\subsection{Ethical oversight and reporting guidelines}

Retrospective analysis of de-identified electronic health records was conducted under institutional review board oversight and applicable HIPAA privacy protections, with informed consent waived for secondary research use; direct patient identifiers were removed prior to modeling, and tabular counts below 11 are suppressed or merged across all reported tables. Source-center records in \datasetname{} were analyzed at the University of California, Irvine, and external validations used credentialed, HIPAA-de-identified public critical-care databases, namely Medical Information Mart for Intensive Care IV (MIMIC-IV) v3.1 \citep{johnson2023mimiciv}, approved by the Institutional Review Boards of Beth Israel Deaconess Medical Center and the Massachusetts Institute of Technology with waived informed consent, and the multicenter Philips eICU Collaborative Research Database (eICU-CRD) v2.0 \citep{pollard2018eicu}, certified as de-identified under HIPAA Safe Harbor standards. Study design, patient-disjoint evaluation, calibration, and subgroup analyses follow the Declaration of Helsinki \citep{wma2013helsinki} and the TRIPOD+AI and STROBE reporting guidelines \citep{collins2024tripodai,vonelm2007strobe}.

\subsection{Unbroken critical-care continuum and external cohorts}
\label{sec:methods_dataset}\label{sec:methods_cohort}\label{app:dataset}\label{app:baseline}\label{app:multicenter}

Patients who require intensive care often spend crucial early hours in the emergency department (ED) or inpatient wards where initial diagnoses, drug allergies, and first-line resuscitation are established before ICU admission. Reconstructed from raw HL7 clinical messages and continuous bedside monitors between April 2015 and December 2016, the \datasetname{} dataset preserves each adult's unbroken critical-care trajectory from emergency arrival through ward and ICU stays in 18,886 adults, 21,344 admissions, and 914,065 prediction times $q$ spaced at a median of 15\,min (initial assessment $q_0$ at a median of 1.34\,h after arrival; Supplementary Tables~\ref{tab:modalities} and~\ref{tab:baseline}). Prolonged high-frequency ICU monitoring contributes the majority of longitudinal prediction times, and patient-disjoint held-out evaluation scores every adult using a model trained strictly without that adult.

Every observation and medication event carries its message-level visibility timestamp $\tau_{\mathrm{vis}}$. At prediction time $q$ ($t_q$, $\tau_q = t_q - t_{\mathrm{adm}} > 0$), enforcing $\tau_{\mathrm{vis}} < t_q$ defines the causal bedside sequences
\begin{equation}
\mathcal{X}_{<q} = \big((c_i, x_i, \Delta_i)\big)_{i \in \mathcal{S}_{2048}(\mathcal{V}_q^{\mathrm{obs}})}, \qquad
\mathcal{M}_{<q} = \big(m_j^{(q)}\big)_{j \in \mathcal{A}_{256}(\mathcal{V}_q^{\mathrm{med}})}, \quad m_j^{(q)} \in \mathbb{R}^{217},
\label{eq:causal_input}
\end{equation}
where $\mathcal{X}_{<q}$ and $\mathcal{M}_{<q}$ denote the causal pre-$q$ physiological observation and medication sequences, $t_q$ and $t_{\mathrm{adm}}$ denote the wall-clock timestamps of prediction time $q$ and hospital arrival, $\tau_q = t_q - t_{\mathrm{adm}} > 0$ denotes elapsed hours since admission, $c_i \in \{1,\dots,15\}$ and $x_i \in \mathbb{R}$ denote the vital-sign or laboratory channel index and recorded measurement value of observation $i$, $\Delta_i = t_q - t_i^{\mathrm{clin}}$ denotes elapsed clinical hours from measurement timestamp $t_i^{\mathrm{clin}}$ to $t_q$, $\mathcal{V}_q^{\mathrm{obs}}$ and $\mathcal{V}_q^{\mathrm{med}}$ denote the sets of physiological observations and medication lifecycle events with visibility timestamp $\tau_{\mathrm{vis}} < t_q$, $\mathcal{S}_{2048}(\cdot)$ retains up to $2{,}048$ most recent visible observations, $\mathcal{A}_{256}(\cdot)$ retains up to $256$ visible medication events prioritizing active orders before recent discontinuations, and $m_j^{(q)} \in \mathbb{R}^{217}$ denotes the semantic vector of medication event $j$ relative to $t_q$ encoding action semantics, lifecycle timing, mapping status, and physiological effect profiles (Supplementary Table~\ref{tab:modalities}). Keeping emergency, ward, and ICU streams on one causal timeline ensures that upon ICU transfer, \proposed{} already sees how the patient deteriorated and responded to initial therapy.

From 18{,}996 source adults in 21{,}465 admissions, excluding 110 adults (121 admissions) without an eligible prediction time yields the 18{,}886 scored adults (21{,}344 admissions and 914{,}065 prediction times) entering patient-disjoint evaluation. Prolonged continuous monitoring in ICU-stay trajectories accounts for 69.8\% (638{,}040 prediction times) of the longitudinal dataset, including 64.4\% (588{,}474 prediction times) recorded while the patient occupies an ICU bed, whereas 18{,}705 adults with eligible first-day decision times ($\tau_q \le 24$\,h; 311{,}641 prediction times) enter first-day prescribing and safety evaluations over the arrival-to-ICU continuum, spanning 1{,}805 adults (4{,}134 units) in the primary indication set and 1{,}666 adults (2{,}702 units) in the 30-task contraindication benchmark. Supplementary Table~\ref{tab:baseline} summarizes baseline demographics, care status, and documented history for all 21{,}344 scored admissions.

To test cross-institution generalization and foundation-model sample efficiency without modifying model architecture, we harmonized MIMIC-IV v3.1 \citep{johnson2023mimiciv} (25{,}263 adults with unbroken emergency-to-ICU trajectories, 31{,}824 stays, and 1{,}534{,}767 prediction times) and multicenter ICU stays in eICU-CRD v2.0 \citep{pollard2018eicu} (138{,}599 adults across 188 community non-teaching and 19 teaching US hospitals, 196{,}869 stays, and 6{,}008{,}226 prediction times) into the unified continuous vital-sign, laboratory, and medication stream schema, the 99-target medication lexicon (10{,}704 certified hospital products covering over 99.96\% of inpatient medication events), and the 38-item, 93-state epistemic history schema of \datasetname{} (Extended Data Table~\ref{tab:app_multicenter_cohorts}). In MIMIC-IV, pre-admission history was extracted from strictly prior-hospitalization discharge records with discharge timestamp $\tau_{\mathrm{disch}}$ preceding emergency arrival timestamp $t_{\mathrm{ed\_in}}$ ($\tau_{\mathrm{disch}} < t_{\mathrm{ed\_in}}$), emergency triage medication reconciliation, prior coded history, and pre-admission intake headers of MIMIC-IV-Note discharge summaries (chief complaint, past medical history, admission medications, allergies, social history, and pre-arrival history of present illness, isolating pre-arrival intake history and excluding hospital-course, examination, laboratory, and discharge sections) via quote-verified extraction cross-validated against linked structured allergy, medication-reconciliation, and prior-diagnosis tables, with strictly pre-decision timestamped availability verified in sensitivity checks ($55.25\%$ capture versus $41.53\%$ without history in timestamp-verified subsets); in eICU-CRD, pre-admission history used admission past-history tables, intake note paths, admission medications, allergies, and baseline resuscitation-limitation entries within $60$\,min of ICU entry (excluding late withdrawal-of-care entries and scoring post-$q$ orders strictly after $t_q$). An independent dual-LLM extraction audit comparing OpenAI and Google large language model extractors across 155 stratified MIMIC-IV admissions (14{,}415 paired history slots) verified 99.0\% exact four-state agreement (Cohen's $\kappa = 0.936$) and 99.93\% documented polarity concordance.

\needspace{4\baselineskip}
\subsection{Structured epistemic patient history}
\label{sec:methods_inputs}\label{app:context_coverage}

Bedside streams $(\mathcal{X}_{<q}, \mathcal{M}_{<q})$ reveal how unstable a patient is right now, not who was in the bed before arrival. In hospital EHRs, that pre-admission identity cannot be recovered from structured tables alone, because clinical free text is the sole source for over three-quarters of documented home medications and over half of prior strokes, chronic liver disease, and valvular disease or cardiac surgery, whereas drug allergies reside mainly in coded segments (Supplementary Table~\ref{tab:cells_by_category}, summarizing the source-chart audit across 18{,}996 source adults prior to the 110-adult eligibility exclusion). For each encounter $a$, a deterministic multi-source pipeline therefore unifies clinical notes, observation reports, and coded HL7 segments across 38 pre-admission history items (238 options) spanning all six clinical categories in Extended Data Table~\ref{tab:input_comparison}, parsing negation, uncertainty, and temporality to separate preexisting conditions from acute current-stay onset.

Instead of compressing notes into an opaque vector that conflates missing records with negative findings, deterministic rules map the 238 options into 93 four-state epistemic variables $f_{a,q}$ paired with 129 training-cohort prescribing priors $b_{a,q}$ (99 order targets and 30 pharmacological action classes),
\begin{equation}
h_{a,q} = \big[\, f_{a,q} \,;\, b_{a,q} \,\big] \in \mathbb{R}^{222}, \qquad f_{a,q} \in \{-1, 0, 0.5, 1\}^{93}, \quad b_{a,q} \in \mathbb{R}^{129},
\label{eq:history_vec}
\end{equation}
where $h_{a,q} \in \mathbb{R}^{222}$ is the patient-history vector for encounter $a$ at prediction time $q$, $[\,\cdot\,;\,\cdot\,]$ denotes vector concatenation, $f_{a,q}$ contains the $93$ four-state epistemic variables separating documented presence ($+1$), qualified or uncertain mention ($+0.5$), explicit clinical denial ($-1$, such as recorded no known allergy), and undocumented status ($0$, masked out of attention so missingness is never treated as negation), and $b_{a,q}$ contains the $129$ smoothed log-odds prescribing priors derived within the training partition from the visible entries of $f_{a,q}$. Because physicians elicit history verbally at bedside intake hours before electronic transcription, we evaluate both arrival intake history ($h_{a,q} \equiv h_a$, the full encounter-level history vector) and strict EHR filing time ($\tau_{\mathrm{vis}} < t_q$), alongside incomplete-history masks and age-and-sex-matched within-partition donor controls. Electronic transcription lags verbal arrival intake (median 14.06\,h for notes and 4.07\,h for reports; $\tau_{\mathrm{vis}}$ uses HL7 receipt \texttt{MSH-7} and $\tau_{\mathrm{ver}}$ uses attested \texttt{OBX-14}/\texttt{TXA} timestamps on the $t_q$ timeline). In a stratified 368-admission source audit, four-state grading confirmed 80.0\% exact four-state agreement across 955 extracted values (remaining differences chiefly $+1$ versus $+0.5$ grading) and 97.5\% confirmed absence across 1{,}770 blank fields (2.0\% qualified mentions, 0.5\% misses), while chronicity filtering verified 90.2\% weighted pre-admission concordance (1.0\% current-stay onset) on an independent 80-unit audit.

\subsection{Comparison with prior bedside ICU models}
\label{sec:related_context}\label{app:compared_models}\label{app:compared_selection}

Of 25 recent papers using ICU data, we kept the 18 whose main problem was prediction or representation learning for ICU patients and whose main evaluation was on ICU tasks. We excluded studies using ICU datasets as a test bed for general time-series or EHR methods \citep{labach2023duett,gu2025tsfmvital}, waveform models \citep{ding2024siamquality,geenjaar2026robustppg,hassanuzzaman2026cardiofm}, or tokenization \citep{guo2026tokenization}, and the YAIB benchmark \citep{vandewater2024yaib}. We added Khadanga et al.~\citep{khadanga2019clinical} as an earlier ICU model that reads clinical notes together with time series. Extended Data Table~\ref{tab:input_comparison} lists all 19 models in this focused comparison \citep{yeche2021ncl,tipirneni2022strats,weatherhead2022trace,burger2024criticalcarefm,king2024efficient,jagd2025bat,jang2025pulseicu,lee2026ehrspc,icarefm2026v2,li2026llm4ehr,devadiga2026physiostack,ji2026record2vec,kang2026tcf,zheng2026rethinking,khadanga2019clinical,king2023multimodal,baldenweg2024mmncl,guo2026cvm,santos2025icubert}. Across all 19 models, only ICU-BERT \citep{santos2025icubert} incorporates one history category, adding documented prior diagnoses on MIMIC-IV without reporting the remaining five categories. General EHR foundation models ingest coded EHR events across visits \citep{li2020behrt,rasmy2021medbert,steinberg2021clmbr,steinberg2024motor,renc2024ethos} and classic severity scores include selected chronic conditions \citep{knaus1985apache,legall1993saps}, yet neither models continuous bedside time series.

Four comparison models encode whole clinical notes. In the model of King et al.~\citep{king2023multimodal}, MM-NCL \citep{baldenweg2024mmncl} and CVM \citep{guo2026cvm}, the notes enter an encoder as a whole, and no category of medical history or baseline status is extracted from them as an input.
The first row is the earliest of the four. Khadanga et al.~\citep{khadanga2019clinical} build an ICU model on MIMIC-III that combines clinical notes with time series to predict in-hospital mortality, decompensation and length of stay. Their inputs are the time series and the note text; they encode the notes as a whole with a CNN and do not extract medical history or baseline status from them as inputs.

One model outside the table is worth noting because it extracts history sections from notes. Lee et al.~\citep{lee2023umse} propose a multimodal EHR prediction model that handles missing modalities, combining MIMIC-IV time series, chest radiographs and emergency-department chief complaints. In an appendix configuration, the Chief Complaint, Past Medical History and Medications on Admission sections of MIMIC-IV-Note discharge summaries replace the chief complaint as the text input; they do not extract allergies, social history or baseline function, and do not state whether these sections were available at prediction time.

\subsection{Patient-conditioned foundation model and optimization}
\label{sec:methods_model}\label{sec:methods_tasks}\label{sec:methods_design}

\proposed{} decouples universal acute physiological dynamics from patient-specific clinical context in two stages (Fig.~\ref{fig:method}). Stage~1 pretrains a shared temporal backbone via self-supervised multi-horizon temporal pretraining on pre-$q$ observations $\mathcal{X}_{<q}$ without history. In Stage~2, temporal encoders map $(\mathcal{X}_{<q}, \mathcal{M}_{<q}, u_q)$ into the current-stay state $r_q \in \mathbb{R}^{256}$, where $u_q \in \mathbb{R}^7$ is the stay-context vector encoding elapsed arrival time, ICU visibility status, visible document and fact counts, history completeness, and latest-note recency (Supplementary Table~\ref{tab:modalities}). Whereas the matched history-blind baseline predicts directly from $\tilde{r}_q = r_q$, \proposed{} projects $(r_q, \tau_q)$ into a bedside query $s_q$ that attends over active non-zero slots of $h_{a,q}$ plus a learnable null slot for undocumented or uninformative histories, retrieving $\tilde{h}_{a,q}$ to form the patient representation $\tilde{r}_q \in \mathbb{R}^{256}$ and driving the 99 medication-order logits (70 drug classes and 29 therapeutic groups) via
\begin{equation}
\begin{aligned}
\tilde{r}_q &= r_q + W_{\mathrm{out}}\,\mathrm{GELU}\Big(W_m\big[\,s_q \odot (W_v \tilde{h}_{a,q})\,;\,\tilde{h}_{a,q}\,\big]\Big), \\
z_q^{\mathrm{ord}} &= W_{\mathrm{ord}}\tilde{r}_q + b_{\mathrm{ord}} + g(r_q, \tau_q) \odot (W_{\mathrm{bg}} h_{a,q}),
\end{aligned}
\label{eq:model_fusion}
\end{equation}
where $s_q = W_s\,\mathrm{LN}(r_q) + w_{\tau}\tau_q \in \mathbb{R}^{64}$ is the layer-normalized bedside query (projection matrix $W_s \in \mathbb{R}^{64 \times 256}$, elapsed-time vector $w_{\tau} \in \mathbb{R}^{64}$), $\tilde{h}_{a,q} \in \mathbb{R}^{64}$ is the attended history representation from equation~\eqref{eq:app_hx_attn}, $\odot$ denotes elementwise multiplication, $\mathrm{GELU}(\cdot)$ denotes the Gaussian error linear unit, $W_v \in \mathbb{R}^{64 \times 64}$, $W_m \in \mathbb{R}^{128 \times 128}$, and zero-initialized $W_{\mathrm{out}} \in \mathbb{R}^{256 \times 128}$ form the residual history fusion block, $z_q^{\mathrm{ord}} \in \mathbb{R}^{99}$ contains the $99$ medication-order logits with head weights $W_{\mathrm{ord}} \in \mathbb{R}^{99 \times 256}$ and bias $b_{\mathrm{ord}} \in \mathbb{R}^{99}$, $W_{\mathrm{bg}} \in \mathbb{R}^{99 \times 222}$ is the direct history-to-order weight matrix, and $g(r_q, \tau_q) \in (0, 2)^{99}$ is the state-and-time gate, while context-gated branches from $\tilde{r}_q$ incorporate training-cohort clinical priors to drive the post-order complication and clinical-outcome heads. From the shared Stage~1 backbone, end-to-end fine-tuning with training-cohort prior initializers $\theta$ and contraindication-margin regularization $\mathcal{R}_{\mathrm{contra}}$ trains \proposed{} alongside an identically configured history-blind baseline.

All models share the patient-disjoint Stage~1 self-supervised physiology backbone (pretrained on pre-$q$ continuous vital-sign and laboratory streams across $0.5$ to $6$\,h horizons via masked Huber and delta objectives without history) followed by a $2{,}766$-step history-blind warm-start (batch $1{,}920$, \texttt{bfloat16}). Pre-$q$ medication events project via $e_j = \mathrm{GELU}(W_{\mathrm{ev}} m_j^{(q)}) \in \mathbb{R}^{64}$ and combine single-query attention (query $W_q\mathrm{LN}(r_q^{(0)}) + w_t \tau_q$, scale $1/8$, null token $e_\varnothing \in \mathbb{R}^{64}$) with the valid-event mean through zero-initialized $W_{\mathrm{med}} \in \mathbb{R}^{256 \times 128}$ to form $r_q \in \mathbb{R}^{256}$, where $r_q^{(0)}$ sums the 4-layer, 8-head physiology Transformer summary and the $u_q \in \mathbb{R}^7$ MLP. During Stage~2, $h_{a,q} = [f_{a,q}; b_{a,q}] \in \mathbb{R}^{222}$ ($93$ epistemic illness states plus $129$ training-cohort smoothed log-odds prescribing features) uses $10\%$ slot dropout over active slot values $\tilde{v}_{a,q,k}$ ($k \le 222$) with an always-active unit null slot ($k = 223$, $\tilde{v}_{a,q,223} = 1$) over active index set $\mathcal{I}_{a,q} \subseteq \{1,\dots,222\} \cup \{223\}$ and embeddings $\{e_k\}_{k=1}^{223} \subset \mathbb{R}^{64}$,
\begin{equation}
\alpha_{q,k} = \frac{\exp(s_q^\top e_k / 8)\,\mathbb{I}[k \in \mathcal{I}_{a,q}]}{\sum_{\ell \in \mathcal{I}_{a,q}} \exp(s_q^\top e_{\ell} / 8)}, \qquad
\tilde{h}_{a,q} = \sum_{k \in \mathcal{I}_{a,q}} (\alpha_{q,k}\,\tilde{v}_{a,q,k})\, e_k \in \mathbb{R}^{64},
\label{eq:app_hx_attn}
\end{equation}
where $\alpha_{q,k}$ is the normalized attention weight on slot $k$ scaled by $1/\sqrt{64} = 1/8$, $\mathbb{I}[\cdot]$ is the indicator function ($1$ when true, $0$ otherwise), $\mathcal{I}_{a,q}$ retains the null slot $k = 223$ plus active non-zero indices $k \in \{1,\dots,222\}$ surviving training slot dropout, $\tilde{v}_{a,q,k}$ equals $h_{a,q,k}/0.9$ during training and $h_{a,q,k}$ at evaluation for $k \le 222$, and $e_k, e_{\ell} \in \mathbb{R}^{64}$ index the learned slot embeddings, recomputing $b_{a,q}$ and clinical priors strictly from unmasked fields whenever $f_{a,q}$ is masked. On the $99$-target order head of the prescribing and safety model, $g(r_q, \tau_q) = 2\,\sigma\!\big(W_{g,2}\,\mathrm{GELU}(W_{g,1}[\mathrm{LN}(r_q);\,\tau_q] + b_{g,1}) + b_{g,2}\big) \in (0, 2)^{99}$ gates $W_{\mathrm{bg}} \in \mathbb{R}^{99 \times 222}$; the unified clinical-outcomes and external-transfer checkpoint appends the $238$ option indicators to expand attention and order-prior conditioning to $460$ active slots ($461$ with null), appends $60$ bedside summary features to the order gate, and combines $\tilde{r}_q$ with gated history projections and fixed-dimension training-cohort chronic-risk ($A_{a,q}M_A$), drug-history ($C_{a,q}M_C$), and history-physiology ($D_{a,q}M_D$) prior blocks and incidence log-odds initializers $\theta$ to form complication and clinical-outcome logits. Stage~2 trains via \texttt{bfloat16} AdamW under $2.74$-million-example budgets (weight decay $0.01$, cosine decay; $7{,}143$ steps at batch $384$, learning rate $2 \times 10^{-5}$ for the $222$-slot checkpoint in Figs.~\ref{fig:hx_main}, \ref{fig:hx_contra_main}, and \ref{fig:patient_journey}b,c; $1{,}949$ steps at batch $1{,}408$, learning rate $3.83 \times 10^{-5}$ for the $460$-slot unified checkpoint in Figs.~\ref{fig:patient_journey}a and \ref{fig:multicenter}; and $596$ steps at batch $4{,}608$, learning rate $6.93 \times 10^{-5}$ for the prior-free $93$-state checkpoint in Figs.~\ref{fig:hx_main}b and \ref{fig:open_world}c), minimizing task cross-entropy, auxiliary physiology losses, and the $\lambda_{\mathrm{safe}}$-weighted unprescribed contraindication margin (with active negative prior weights $w_{q,c} \ge 0$),
\begin{equation}
\mathcal{R}_{\mathrm{contra}} = \frac{\sum_{q,c} w_{q,c}\,\max\!\big(0,\; z_{q,c}^{\mathrm{ord}} - z_{q,c}^{\mathrm{ref}} + \gamma\big)}{\max\!\big(1,\; \sum_{q,c} w_{q,c}\big)},
\label{eq:app_contra_reg}
\end{equation}
where $q$ indexes mini-batch prediction times, $c \in \{1,\dots,99\}$ indexes medication targets, $w_{q,c} = -b_{a,q,c}$ when target $c$ is known to be unprescribed at query $q$ and $b_{a,q,c} \le -0.25$ and $0$ otherwise, $z_{q,c}^{\mathrm{ord}}$ and $z_{q,c}^{\mathrm{ref}}$ are the $c$-th components of $z_q^{\mathrm{ord}}$ and the detached history-free reference logits $z_q^{\mathrm{ref}} = \mathrm{sg}(W_{\mathrm{ord}})\,\mathrm{sg}(r_q) + \mathrm{sg}(b_{\mathrm{ord}})$ under stop-gradient operator $\mathrm{sg}(\cdot)$, $\gamma = 0.10$ is the hinge logit margin ($\lambda_{\mathrm{safe}} = 0.03$) for the prescribing and safety checkpoint, and the unified checkpoint applies the smooth $\mathrm{softplus}(z_{q,c}^{\mathrm{ord}} - z_{q,c}^{\mathrm{ref}} + \gamma)$ analog ($\gamma = 0.40, \lambda_{\mathrm{safe}} = 0.08$). Controlled retrainings in Results omit $\theta$ and $\mathcal{R}_{\mathrm{contra}}$ ($93.6\%$ strong, $84.1\%$ moderate, and $72.7\%$ substitution avoidance), delete $b_{a,q}$, $W_{\mathrm{bg}}$, $\theta$, and $\mathcal{R}_{\mathrm{contra}}$ to retain only the $93$ states $f_{a,q}$ ($94$ slots with null), replace structured history on the shared backbone with a multi-scale 1D-CNN ($k=1,3,5$) and self-attention encoder over $1{,}024$-token note and HL7 sequences ($32.2\%$ avoidance during active substitution), train strictly on chart-verified pre-$q$ filings ($67.5\%$ benchmark and $81.1\%$ strong avoidance versus $55.8\%$ and $61.0\%$ baselines), or apply nested training-time history masking ($+0.39$\,percentage points (pp) incomplete-history capture and $+0.51$\,pp benchmark avoidance shift).

\subsection{Zero-shot transfer and sample-efficient adaptation protocol}

For cross-hospital tests in MIMIC-IV and 207 eICU-CRD hospitals, frozen \proposed{} checkpoints ran in pure \texttt{bfloat16} precision without architectural edits, evaluating partition-matched frozen 460-slot unified checkpoints for zero-shot safety and 0\% scaling against donor charts and no history (Fig.~\ref{fig:multicenter} and Extended Data Table~\ref{tab:app_multicenter_results}; 0\% no-history uses the frozen history-blind checkpoint). Because source prescribing log-odds priors reflect source-hospital base order rates prior to local recalibration (Supplementary Table~\ref{tab:app_fig6_scaling}), zero-shot indicated capture and epistemic tests against binary ($+1$ only) and closed-world ($-1$ for unrecorded fields) coding use the prior-free 93-state checkpoint omitting $b_{a,q}$ (Fig.~\ref{fig:open_world}c). In two held-out MIMIC-IV partitions ($6{,}317$ adults) and one held-out split across $204$ eICU-CRD hospitals ($17{,}329$ adults), continual fine-tuning from 0\% over nested 2\% to 100\% patient budgets (3.5-effective-epoch cap, matched batch and step budgets with L2 source-weight anchoring) was compared against history-blind and standard cross-entropy target-hospital scratch models trained on local records alone across all eight prescribing, medication-safety, and 10-outcome and 23-outcome macro-AUROC domains (Fig.~\ref{fig:multicenter} and Supplementary Table~\ref{tab:app_fig6_scaling}). For full-cohort external adaptation across eight patient-disjoint partitions, \proposed{} was fine-tuned end-to-end from the pretrained \datasetname{} physiology backbone (detached base-order safety-margin readout over heterogeneous eICU-CRD formularies) for 10-outcome macro-averaged decision-curve net benefit (1\% to 50\% thresholds), 48-h post-drug organ injury, alarm reduction (Extended Data Figs.~\ref{fig:ed_benchmarks} and~\ref{fig:ed_impact}), and 0\% to 100\% history-slot erasure in MIMIC-IV (Fig.~\ref{fig:open_world}b). Paired continuum tests in MIMIC-IV ($25{,}220$ adults with post-ICU prediction times, $1{,}348{,}985$ post-ICU timepoints) compared ICU-only streams without history, emergency-to-ICU streams without history, and unbroken streams with full history against 1,024-token Note Transformers (matching the source whole-note encoder), prior-ICD models, histogram-based gradient-boosted decision trees (HistGBDT), rolling 24-h pre-query SAPS-II and SOFA, and APACHE IV and IVa (Fig.~\ref{fig:open_world}d,e). External eICU-CRD safety benchmarks evaluate all prespecified pairs with recorded target exposures in the eICU-CRD schema, comprising $22$ benchmark pairs, $21$ strong-avoidance pairs, $3$ moderate-avoidance pairs, $6$ active therapeutic-substitution scenarios, and all $6$ same-value bedside disambiguation tests. Across external longitudinal equal-stay-weighted evaluations, the $23$-outcome set spans the $10$ major arrival outcomes (hospital stay $> 7$\,days, in-hospital mortality, discharge to a care facility, first systemic vasopressor within $24$\,h, clinical deterioration within $48$\,h, cardiac arrest or CPR, death within $48$\,h, death within $24$\,h, new systemic antibacterial within $24$\,h, and hyperkalemia within $48$\,h) plus $13$ additional longitudinal outcomes evaluated with strict pre-$q$ prevalent exclusions, namely $48$-h KDIGO acute kidney injury, $48$-h hypoglycemia ($\text{glucose} < 70$\,mg/dL), $48$-h hyponatremia ($\mathrm{Na}^+ < 130$\,mmol/L), $48$-h hypoxemia ($\mathrm{SpO}_2 < 90\%$ sustained $\ge 5$\,min), $48$-h hypotension ($\mathrm{MAP} < 65$\,mmHg sustained $\ge 5$\,min), $48$-h tachycardia ($\mathrm{HR} \ge 130$\,bpm sustained $\ge 5$\,min), $48$-h hemoglobin decline ($\ge 2$\,g/dL drop), $30$-day hospital readmission among live discharges (same-health-system subsequent ICU stay in eICU-CRD), respiratory failure proxy ($48$-h invasive ventilation or $\mathrm{SpO}_2 < 90\%$, or $\mathrm{PaO}_2/\mathrm{FiO}_2 < 100$ in source center), hepatic dysfunction ($48$-h bilirubin $\ge 1.2$\,mg/dL), five-system SOFA organ dysfunction ($\ge 2$ newly affected organ systems among renal, vasopressor, hypotension, respiratory, and hepatic criteria), $12$-h blood transfusion proxy (blood-component order), and $24$-h Sepsis-3 onset proxy (suspected infection with worsening organ dysfunction).

\subsection{Evaluation protocols, calibration, and statistical analysis}

For each indicated admission-medication unit $u \in \mathcal{U}$ with first-day pre-order prediction times $\mathcal{Q}_u$ preceding an order within $24$\,h and binary alert $\hat{y}_u^{(m)}(q) \in \{0, 1\}$ under arm $m$, within-unit capture and missed-order ratio equal
\begin{equation}
\begin{aligned}
\mathrm{Capture}(m) &= \frac{1}{|\mathcal{U}|} \sum_{u \in \mathcal{U}} \frac{1}{|\mathcal{Q}_u|} \sum_{q \in \mathcal{Q}_u} \hat{y}_u^{(m)}(q), \\
\mathrm{Miss}(m) &= 1 - \mathrm{Capture}(m), \qquad
\mathrm{MRR}(m) = \frac{\mathrm{Miss}(m)}{\mathrm{Miss}(\mathrm{none})},
\end{aligned}
\label{eq:app_capture}
\end{equation}
where $|\cdot|$ denotes cardinality, $\mathcal{U}$ the indicated admission-medication units, $\mathcal{Q}_u$ first-day pre-order prediction times, $\hat{y}_u^{(m)}(q) \in \{0, 1\}$ the binary alert at matched calibration alert count, $\mathrm{Capture}(m)$ and $\mathrm{Miss}(m)$ mean capture and miss rates, and $\mathrm{MRR}(m)$ the missed-order ratio versus history-blind reference $m = \mathrm{none}$. For the separate prespecified one-to-one $30$-task contraindication benchmark ($2{,}702$ units in $1{,}666$ adults, spanning $10$ strong, $6$ moderate, and $14$ routine-practice definitions) and $45$ clinical pairs in Supplementary Table~\ref{tab:app_hx_contra} split by training first-day exposed-to-unexposed prescribing ratios into strong avoidance ($\le 0.50$, $29$ pairs), moderate avoidance ($> 0.50$ to $< 1.00$, $4$ pairs), and pairs not avoided in observed practice ($\ge 1.00$, $12$ pairs), avoidance over pre-order times $\mathcal{Q}_u^{\mathrm{contra}}$ equals
\begin{equation}
\begin{aligned}
\mathrm{Alert}_{\mathrm{contra}}(m) &= \frac{1}{|\mathcal{U}_{\mathrm{contra}}|} \sum_{u \in \mathcal{U}_{\mathrm{contra}}} \frac{1}{|\mathcal{Q}_u^{\mathrm{contra}}|} \sum_{q \in \mathcal{Q}_u^{\mathrm{contra}}} \hat{y}_u^{(m)}(q), \\
\mathrm{Avoidance}(m) &= 1 - \mathrm{Alert}_{\mathrm{contra}}(m),
\end{aligned}
\label{eq:app_contra_alert}
\end{equation}
where $\mathcal{U}_{\mathrm{contra}}$ denotes contraindicated admission-medication units, $\mathcal{Q}_u^{\mathrm{contra}}$ unprescribed first-day prediction times, $\hat{y}_u^{(m)}(q)$ alerts at $0.50$ positive-order recall, and $\mathrm{Alert}_{\mathrm{contra}}(m)$ and $\mathrm{Avoidance}(m)$ mean alerted and avoided rates. Active substitution ($7$ scenarios) and same-value bedside disambiguation ($6$ vital-sign and laboratory tests) compute one minus the alerted fraction given a safe substitute order or matched abnormal bedside measurement. For trajectories, Fig.~\ref{fig:patient_journey}b sums pre-order alerts over $\tau \in \{2,6,12,24\}$\,h in ICU stays ($1{,}107$ units, $464$ adults) under complete, incomplete (omitting each pair's primary diagnosis, as in Fig.~\ref{fig:hx_main}a), and no history, Fig.~\ref{fig:patient_journey}c (top) reports $\ge 1$-alert distinct-drug capture under complete, incomplete (omitting each pair's primary diagnosis), and no history, and Fig.~\ref{fig:patient_journey}c (middle) evaluates equation~\eqref{eq:app_contra_alert} over $10$ avoided tasks under complete, incomplete (coarse 42-family rollup), and no history ($1{,}262$ units, $1{,}073$ adults; within $12 < \tau_q \le 24$\,h, ICU capture with 95\% CI half-widths is $71.5\% \pm 5.5\text{\,pp}$ versus $48.1\% \pm 5.9\text{\,pp}$ in $298$ units of $200$ adults, $66.0\% \pm 3.3\text{\,pp}$ versus $37.5\% \pm 3.5\text{\,pp}$ in $833$ units overall, and strong avoidance $97.9\% \pm 0.4\text{\,pp}$ versus $86.4\% \pm 1.0\text{\,pp}$ over $5{,}104$ unit windows). Post-order warnings average $y_{q,h}(1 - \hat{y}_{q,h}^{(m)})$ over $48$-h post-order complication windows $(t_q, t_q + 48\text{\,h}]$ for endpoints $h$ after the first visible uncanceled order ($\tau_{\mathrm{vis}}^{\mathrm{first}}(a,c) < t_q$; Extended Data Table~\ref{tab:hx_harm}, $839$ exposed adults across $2{,}767$ units versus $609$ unrelated-history negative controls in $3{,}010$ units), spanning eight prespecified endpoints with pre-$q$ prevalent exclusions, namely acute kidney injury (creatinine rise $\ge 0.3$\,mg/dL within $48$\,h or $\ge 1.5\times$ 7-day baseline minimum, excluding pre-existing end-stage renal disease), hyperkalemia ($\mathrm{K}^+ \ge 5.5$\,mmol/L), hypoglycemia ($\text{glucose} < 70$\,mg/dL), hyponatremia ($\mathrm{Na}^+ < 130$\,mmol/L), hypoxemia ($\mathrm{SpO}_2 < 90\%$ sustained $\ge 5$\,min), hypotension ($\mathrm{MAP} < 65$\,mmHg sustained $\ge 5$\,min), hemoglobin decline ($\ge 2$\,g/dL drop), and tachycardia ($\mathrm{HR} \ge 130$\,bpm sustained $\ge 5$\,min), and Fig.~\ref{fig:hx_main}d plots relative missed-warning reductions $(1 - \mathrm{Miss}(m)/\mathrm{Miss}(\mathrm{none})) \times 100\%$. For initial-assessment risk across the ten major arrival outcomes (Extended Data Tables~\ref{tab:hx_major_q0} and~\ref{tab:app_major_q0_defs}), eligible stay denominators reflect outcome-specific observation and censoring windows, comprising discharge to a skilled nursing, rehabilitation, or long-term care facility among alive inpatient admissions ($n = 1{,}254$ stays, $105$ events, $8.4\%$), in-hospital death before discharge ($n = 21{,}292$ stays, $306$ events, $1.4\%$), total hospital stay $> 168$\,h at $q_0 \le 168$\,h ($n = 21{,}331$ stays, $936$ events, $4.4\%$), first systemic vasopressor within $(t_{q_0}, t_{q_0} + 24\text{\,h}]$ ($n = 4{,}666$ medication-covered vasopressor-naive stays observed through $24$\,h or initiating within $24$\,h, $135$ events, $2.9\%$), clinical deterioration via first systemic vasopressor or death within $(t_{q_0}, t_{q_0} + 48\text{\,h}]$ ($n = 3{,}329$ eligible stays, $235$ events, $7.1\%$), coded cardiac arrest or CPR after $q_0$ ($n = 5{,}469$ stays with coding coverage, $89$ events, $1.6\%$), death within $48$\,h among stays observed $\ge 48$\,h or dying within $48$\,h ($n = 4{,}022$ stays, $128$ events, $3.2\%$), death within $24$\,h among stays observed $\ge 24$\,h or dying within $24$\,h ($n = 5{,}749$ stays, $89$ events, $1.5\%$), first systemic antibacterial within $24$\,h ($n = 4{,}351$ antibiotic-naive stays, $1{,}330$ events, $30.6\%$), and hyperkalemia $\ge 5.5$\,mmol/L within $(t_{q_0}, t_{q_0} + 48\text{\,h}]$ ($n = 3{,}028$ non-prevalent stays with $48$-h laboratory follow-up, $103$ events, $3.4\%$), where Incomplete history masks $51$ major organ-failure or terminal codes and home medications and Pre-arrival EHR only restricts history to records filed before $t_{q_0}$ ($\tau_{\mathrm{vis}} < t_{q_0}$).

In eight patient-disjoint partitions ($\mathrm{a}$ to $\mathrm{h}$), partition $k$ is scored only by $M^{(-k)}$ trained without $k$, with all thresholds and calibrators locked in partitions $j \neq k$. Indication, timing, and complication analyses target $0.50$ no-history recall at matched cohort-wide calibration alert counts; contraindication analyses lock per-drug thresholds at $0.50$ positive recall (retaining $67.7\% \pm 4.0\text{\,pp}$ recall under own history versus $67.3\% \pm 3.9\text{\,pp}$ under no history and $0.0\%$ under rule bans in $384$ prescribed units across the $12$ pairs not avoided in observed practice in $310$ adults, 95\% CI half-widths). Extended Data Table~\ref{tab:hx_routine} fits patient-disjoint L2 logistic Platt calibration over $q_0$ ($h \le 24$\,h) logits over $13$ bedside families ($63$ drug classes) in $1{,}089$ ICU adults ($4{,}044$ hospital-wide) at $50\%$ to $80\%$ recall, and Extended Data Table~\ref{tab:hx_major_q0} fits L2 logistic regression ($C = 0.05$) over held-out logits and four demographic features (centered age, unrecorded-age, female, and male) inside $j \neq k$. Plotted error bars denote 1 s.e.m. and tabular $\pm$ half-widths denote two-sided 95\% confidence limits via paired patient-cluster bootstrap resampling ($2{,}000$ resamples). External evaluations also report 10-bin expected calibration error (ECE), Brier score, standardized 48-h post-drug injury across risk quintiles ($1$ to $5$ within drug-organ and acuity strata over 24-h drug-organ trials, 1 s.e.m. bootstrap versus eICU-CRD donor; Extended Data Fig.~\ref{fig:ed_benchmarks}a), never-ordered stay-drug false-alarm cuts (Extended Data Fig.~\ref{fig:ed_impact}c), hospital summaries, and subgroups by teaching status, bed capacity (recorded in $166$ eICU-CRD hospitals), age, sex, and race or ethnicity.

\backmatter

\bibliography{references}

\clearpage
\section*{Extended Data}
\setcounter{figure}{0}
\renewcommand{\figurename}{Extended Data Fig.}
\renewcommand{\thefigure}{\arabic{figure}}
\renewcommand{\theHfigure}{EDFig\arabic{figure}}
\setcounter{table}{0}
\renewcommand{\tablename}{Extended Data Table}
\renewcommand{\thetable}{\arabic{table}}
\renewcommand{\theHtable}{ED\arabic{table}}

\begin{figure}[!htp]
\centering
\includegraphics[width=\textwidth]{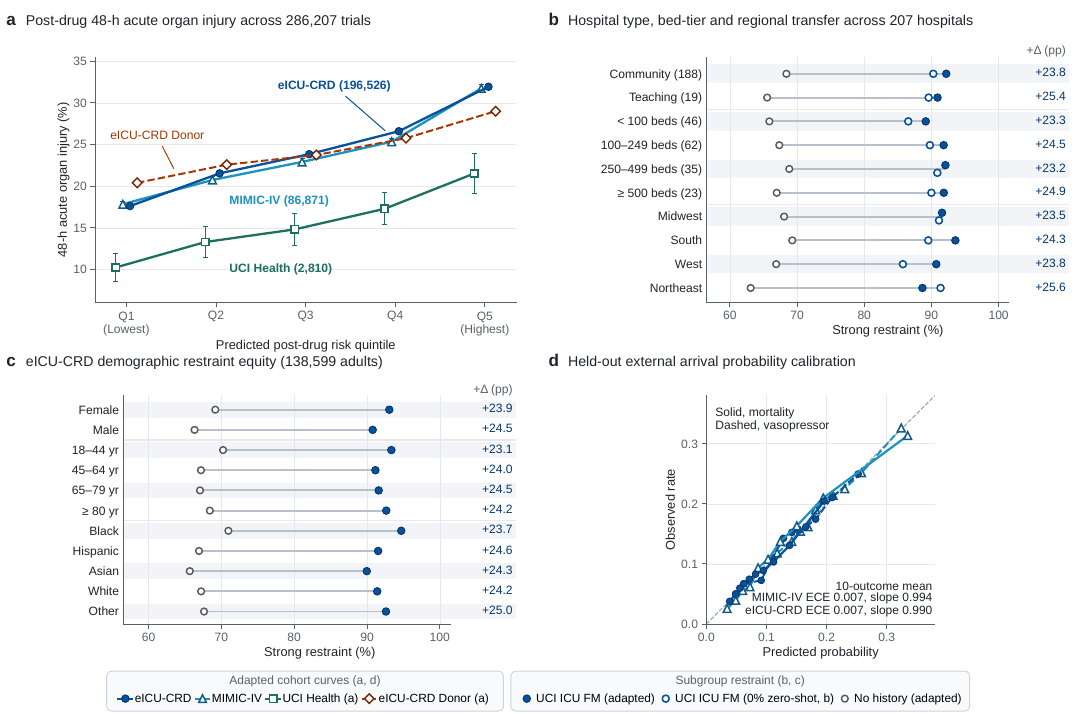}
\input{ed_fig1_caption}
\end{figure}
\FloatBarrier\clearpage

\begin{figure}[!tp]
\centering
\includegraphics[width=\textwidth]{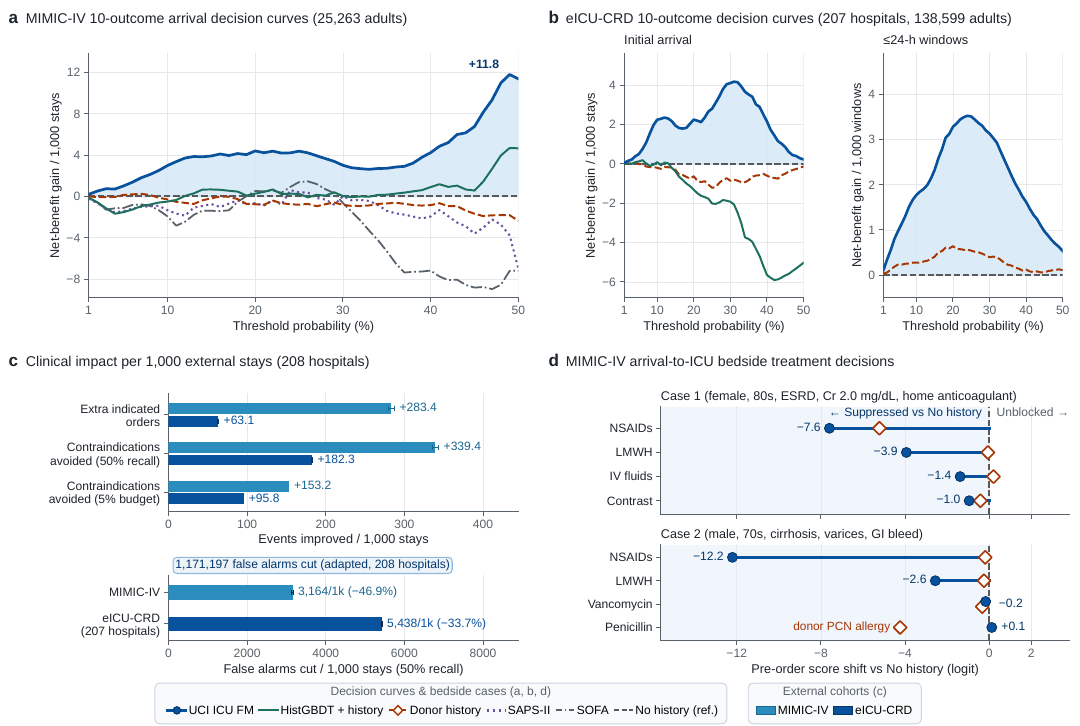}
\input{ed_fig2_caption}
\end{figure}
\FloatBarrier\clearpage

\begin{table}[!htbp]
\centering
\caption{\textbf{Pre-admission history inputs and evaluated cohorts across bedside ICU models.}}
\label{tab:input_comparison}
\fontsize{8.0pt}{9.8pt}\selectfont
\setlength{\tabcolsep}{1.0pt}
\renewcommand{\arraystretch}{1.12}
\newcommand{\inputcheck}{\textcolor{black!85}{\checkmark}}
\newcommand{\inputdash}{\textcolor{black!32}{\textendash}}
\newcommand{\inputhead}[1]{\textbf{\shortstack{#1}}}
\newcommand{\inputcell}[1]{\shortstack[l]{#1}}
\newcommand{\inputgroup}[1]{\multicolumn{10}{@{}l}{\textit{#1}}\\}
\begin{tabular*}{\textwidth}{@{\extracolsep{\fill}}llcccccccl@{}}
\toprule
 & & & \multicolumn{6}{c}{\textbf{Structured pre-admission history}} & \\
\cmidrule(lr){4-9}
\textbf{Model} & \textbf{Datasets} & \inputhead{In-stay\\TS} &
\inputhead{Prior\\diagnoses} & \inputhead{Prior\\surgery or\\hospitalization} &
\inputhead{Home\\meds} & \textbf{Allergies} & \inputhead{Social\\history} &
\inputhead{Baseline\\function} & \textbf{\shortstack[l]{Clinical\\notes}}\\
\midrule
\inputgroup{Bedside time-series models (14)}
NCL \citep{yeche2021ncl} & MIMIC-III, P19 & \inputcheck & \inputdash & \inputdash & \inputdash & \inputdash & \inputdash & \inputdash & \inputdash\\
STraTS \citep{tipirneni2022strats} & MIMIC-III, P12 & \inputcheck & \inputdash & \inputdash & \inputdash & \inputdash & \inputdash & \inputdash & \inputdash\\
TRACE \citep{weatherhead2022trace} & HiRID, SickKids PICU & \inputcheck & \inputdash & \inputdash & \inputdash & \inputdash & \inputdash & \inputdash & \inputdash\\
Burger et al.\ \citep{burger2024criticalcarefm} & 8 ICU datasets & \inputcheck & \inputdash & \inputdash & \inputdash & \inputdash & \inputdash & \inputdash & \inputdash\\
King et al.\ \citep{king2024efficient} & MIMIC-III & \inputcheck & \inputdash & \inputdash & \inputdash & \inputdash & \inputdash & \inputdash & \inputdash\\
BAT \citep{jagd2025bat} & MIMIC-III/IV, eICU & \inputcheck & \inputdash & \inputdash & \inputdash & \inputdash & \inputdash & \inputdash & \inputdash\\
PULSE-ICU \citep{jang2025pulseicu} & MIMIC-IV & \inputcheck & \inputdash & \inputdash & \inputdash & \inputdash & \inputdash & \inputdash & \inputdash\\
EHR-SPC \citep{lee2026ehrspc} & MIMIC-IV & \inputcheck & \inputdash & \inputdash & \inputdash & \inputdash & \inputdash & \inputdash & \inputdash\\
ICareFM \citep{icarefm2026v2} & 11 ICU datasets & \inputcheck & \inputdash & \inputdash & \inputdash & \inputdash & \inputdash & \inputdash & \inputdash\\
LLM4EHR \citep{li2026llm4ehr} & MIMIC-IV & \inputcheck & \inputdash & \inputdash & \inputdash & \inputdash & \inputdash & \inputdash & \inputdash\\
PhysioStack \citep{devadiga2026physiostack} & SafeICU (PICU) & \inputcheck & \inputdash & \inputdash & \inputdash & \inputdash & \inputdash & \inputdash & \inputdash\\
Record2Vec \citep{ji2026record2vec} & MIMIC-IV, HiRID, PPICU & \inputcheck & \inputdash & \inputdash & \inputdash & \inputdash & \inputdash & \inputdash & \inputdash\\
TCF \citep{kang2026tcf} & MIMIC-III/IV & \inputcheck & \inputdash & \inputdash & \inputdash & \inputdash & \inputdash & \inputdash & \inputdash\\
Zheng et al.\ \citep{zheng2026rethinking} & MIMIC-III, P12, AFDB & \inputcheck & \inputdash & \inputdash & \inputdash & \inputdash & \inputdash & \inputdash & \inputdash\\
\addlinespace[2pt]
\inputgroup{Time series and whole-note encoders (4)}
Khadanga et al.\ \citep{khadanga2019clinical} & MIMIC-III & \inputcheck & \inputdash & \inputdash & \inputdash & \inputdash & \inputdash & \inputdash & Raw text\\
King et al.\ \citep{king2023multimodal} & MIMIC-III & \inputcheck & \inputdash & \inputdash & \inputdash & \inputdash & \inputdash & \inputdash & Pretrain text\\
MM-NCL \citep{baldenweg2024mmncl} & MIMIC-III & \inputcheck & \inputdash & \inputdash & \inputdash & \inputdash & \inputdash & \inputdash & Pretrain text\\
CVM \citep{guo2026cvm} & MIMIC-IV & \inputcheck & \inputdash & \inputdash & \inputdash & \inputdash & \inputdash & \inputdash & Note images\\
\addlinespace[2pt]
\inputgroup{Time series and prior diagnoses (1)}
ICU-BERT \citep{santos2025icubert} & MIMIC-IV & \inputcheck & \inputcheck & \inputdash & \inputdash & \inputdash & \inputdash & \inputdash & \inputdash\\
\midrule
\textbf{\proposed{}} & \parbox[c]{88pt}{\raggedright\textbf{\datasetname, MIMIC-IV, eICU}} & \inputcheck & \inputcheck & \inputcheck & \inputcheck & \inputcheck & \inputcheck & \inputcheck & \inputcell{\textbf{Structured}\\\textbf{(38 items)}}\\
\bottomrule
\end{tabular*}

\vspace{4pt}
\begin{minipage}{\textwidth}
\fontsize{7.5pt}{9.2pt}\selectfont\raggedright
\inputcheck{} indicates reported pre-admission input and \inputdash{} indicates unreported input. Datasets list evaluated cohorts (selection criteria in Methods); \proposed{} pretrains on \datasetname{} and transfers across MIMIC-IV and 207 eICU-CRD hospitals ($182{,}748$ adults across $209$ hospitals). AFDB, MIT-BIH Atrial Fibrillation Database; P12 and P19, PhysioNet Computing in Cardiology 2012 and 2019; PICU, pediatric ICU; TS, bedside time series.\par
\end{minipage}
\end{table}

\FloatBarrier\clearpage

\begin{table}[!htbp]
\centering
\caption{\textbf{Cohort scale, hospital composition, and clinical stream harmonization across 209 US hospitals.}}
\label{tab:app_multicenter_cohorts}
\fontsize{8.5pt}{10.8pt}\selectfont
\setlength{\tabcolsep}{2.0pt}
\renewcommand{\arraystretch}{1.24}
\begin{tabular*}{\textwidth}{@{\extracolsep{\fill}}>{\raggedright\arraybackslash}p{0.37\textwidth}rrrr@{}}
\toprule
\textbf{Characteristic} & \textbf{\datasetname{}} & \textbf{MIMIC-IV} & \textbf{eICU-CRD} & \textbf{Total (209 hospitals)} \\
\midrule
Hospitals (teaching / community) & 1 (1 / 0) & 1 (1 / 0) & 207 (19 / 188) & \textbf{209 (21 / 188)} \\
Scored unique adult patients & 18{,}886 & 25{,}263 & 138{,}599 & \textbf{182{,}748} \\
Scored hospital and ICU stays & 21{,}344 & 31{,}824 & 196{,}869 & \textbf{250{,}037} \\
Causal longitudinal prediction times $q$ & 914{,}065 & 1{,}534{,}767 & 6{,}008{,}226 & \textbf{8{,}457{,}058} \\
Bedside physiological events (vitals and labs) & 42{,}898{,}150 & 23{,}174{,}581 & 108{,}096{,}246 & \textbf{174{,}168{,}977} \\
Medication events mapped to 99-target lexicon & 100.00\% & 99.96\% & 99.99\% & \textbf{$>$99.96\%} \\
\bottomrule
\end{tabular*}
\par\vspace{5pt}
\begin{minipage}{\textwidth}\fontsize{8.0pt}{9.8pt}\selectfont\raggedright
All three cohorts are harmonized to 7 vital-sign and 8 serial laboratory streams, a 99-target inpatient medication lexicon covering 10{,}704 hospital products, and the 38-item, 93-state pre-admission history schema (Methods). Bold indicates combined totals across all 209 hospitals.
\end{minipage}
\end{table}

\begin{table}[!htbp]
\centering
\caption{\textbf{Patient-identity and mechanism controls on first-day indicated medication capture.}}
\label{tab:hx_history_controls}
\fontsize{7.8pt}{9.6pt}\selectfont
\renewcommand{\arraystretch}{1.16}
\setlength{\tabcolsep}{1.5pt}
\begin{tabular*}{\textwidth}{@{\extracolsep{\fill}}
  >{\raggedright\arraybackslash}p{0.26\textwidth}
  c c c c r
  >{\raggedright\arraybackslash}p{0.25\textwidth} @{}}
\toprule
\textbf{Model condition} &
\textbf{Bedside} &
\shortstack[c]{\textbf{Training}\\[-1pt]\textbf{history}} &
\shortstack[c]{\textbf{Inference}\\[-1pt]\textbf{history}} &
\shortstack[c]{\textbf{Cohort}\\[-1pt]\textbf{priors}} &
\shortstack[r]{\textbf{Timely}\\[-1pt]\textbf{capture}} &
\textbf{Clinical mechanism tested} \\
\midrule
\textbf{\proposed{} (own history)} & \checkmark & \textbf{Own} & \textbf{Own} & \checkmark & \textbf{84.4\%\,\(\pm\)\,1.3} & \textbf{Full patient-conditioned model} \\
\midrule
\multicolumn{7}{@{}l}{\textit{Patient-identity and representation specificity}} \\
No-history model (baseline) & \checkmark & --- & --- & --- & 57.0\%\,\(\pm\)\,1.7 & Bedside streams without history \\
Donor history at inference & \checkmark & Own & Donor & \checkmark & 54.4\%\,\(\pm\)\,2.0 & Requires right patient's chart \\
Mismatched training \& inference & \checkmark & Donor & Donor & \checkmark & 59.0\%\,\(\pm\)\,1.8 & Not extra parameters or regularization \\
Neural whole-note encoder & \checkmark & Raw notes & Raw notes & --- & 66.3\%\,\(\pm\)\,1.7 & Raw note pooling trails structured history \\
\midrule
\multicolumn{7}{@{}l}{\textit{Prior-free illness inference and real-time EHR filing}} \\
Structured illness states only & \checkmark & Own (93 states) & Own (93 states) & --- & \textbf{77.8\%\,\(\pm\)\,1.4} & Learned from 93 illness states alone \\
Pre-decision filed EHR only & \checkmark & Own (filed) & Own (filed) & \checkmark & \textbf{68.7\%\,\(\pm\)\,1.6} & Real-time already-filed records only \\
Without prior initialization or safety margin & \checkmark & Own & Own & \checkmark & \textbf{84.4\%\,\(\pm\)\,1.3} & Holds without prior weights or safety margin \\
Home medications \& allergies masked & \checkmark & Own & Own (masked) & \checkmark & \textbf{86.4\%\,\(\pm\)\,1.1} & Infers care from chronic diagnoses \\
\bottomrule
\end{tabular*}
\par\vspace{4pt}
\begin{minipage}{\textwidth}\fontsize{7.5pt}{9.2pt}\selectfont\raggedright
Evaluated across 4{,}134 indicated admission-medication units in 1{,}805 \datasetname{} adults at matched alert volume. Values after \(\pm\) denote two-sided 95\% paired patient-cluster bootstrap half-widths in percentage points ($2{,}000$ resamples). Bold indicates \proposed{} and own-history mechanism controls, dashes indicate omitted inputs, and cohort priors denote training-cohort prescribing log-odds features and history-to-order offsets.
\end{minipage}
\end{table}

\FloatBarrier\clearpage

\begin{table}[!htbp]
\centering
\caption{\textbf{Initial-assessment ICU medication-alert precision and false alarms across recall targets.}}
\label{tab:hx_routine}
\fontsize{8.0pt}{9.8pt}\selectfont
\setlength{\tabcolsep}{2.0pt}
\renewcommand{\arraystretch}{1.14}
\begin{tabular*}{\textwidth}{@{\extracolsep{\fill}}clrrrrrr@{}}
\toprule
\shortstack[c]{\textbf{Recall}\\[-1pt]\textbf{target}} & \textbf{History input}
  & \textbf{Precision} & \textbf{Recall}
  & \shortstack[r]{\textbf{False positive}\\[-1pt]\textbf{rate}}
  & \shortstack[r]{\textbf{False negative}\\[-1pt]\textbf{rate}}
  & \textbf{FP} & \textbf{FN} \\
\midrule
\textbf{50\%} & \textbf{\proposed{} (own history)} & \textbf{93.22\%\,\(\pm\)\,0.85} & 49.54\%\,\(\pm\)\,1.04 & \textbf{5.69\%\,\(\pm\)\,0.67} & 50.46\%\,\(\pm\)\,1.04 & \textbf{283} & 3{,}963 \\
     & Donor history & 90.40\%\,\(\pm\)\,1.00 & 49.41\%\,\(\pm\)\,0.96 & 8.28\%\,\(\pm\)\,0.87 & 50.59\%\,\(\pm\)\,0.96 & 412 & 3{,}973 \\
     & No history    & 90.41\%\,\(\pm\)\,0.97 & 50.06\%\,\(\pm\)\,1.03 & 8.38\%\,\(\pm\)\,0.81 & 49.94\%\,\(\pm\)\,1.03 & 417 & 3{,}922 \\
\addlinespace[3pt]
\textbf{60\%} & \textbf{\proposed{} (own history)} & \textbf{90.34\%\,\(\pm\)\,0.94} & 59.65\%\,\(\pm\)\,1.11 & \textbf{10.06\%\,\(\pm\)\,0.97} & 40.35\%\,\(\pm\)\,1.11 & \textbf{501} & 3{,}169 \\
     & Donor history & 85.45\%\,\(\pm\)\,1.03 & 59.37\%\,\(\pm\)\,1.05 & 15.95\%\,\(\pm\)\,1.10 & 40.63\%\,\(\pm\)\,1.05 & 794 & 3{,}191 \\
     & No history    & 85.82\%\,\(\pm\)\,1.00 & 59.72\%\,\(\pm\)\,1.08 & 15.57\%\,\(\pm\)\,1.01 & 40.28\%\,\(\pm\)\,1.08 & 775 & 3{,}163 \\
\addlinespace[3pt]
\textbf{70\%} & \textbf{\proposed{} (own history)} & \textbf{86.42\%\,\(\pm\)\,1.00} & 69.04\%\,\(\pm\)\,1.13 & \textbf{17.12\%\,\(\pm\)\,1.25} & 30.96\%\,\(\pm\)\,1.13 & \textbf{852} & 2{,}431 \\
     & Donor history & 81.65\%\,\(\pm\)\,1.03 & 69.34\%\,\(\pm\)\,0.92 & 24.59\%\,\(\pm\)\,1.16 & 30.66\%\,\(\pm\)\,0.92 & 1{,}224 & 2{,}408 \\
     & No history    & 81.75\%\,\(\pm\)\,1.00 & 69.64\%\,\(\pm\)\,0.90 & 24.53\%\,\(\pm\)\,1.07 & 30.36\%\,\(\pm\)\,0.90 & 1{,}221 & 2{,}384 \\
\addlinespace[3pt]
\textbf{80\%} & \textbf{\proposed{} (own history)} & \textbf{80.46\%\,\(\pm\)\,1.05} & 78.73\%\,\(\pm\)\,0.99 & \textbf{30.17\%\,\(\pm\)\,1.50} & 21.27\%\,\(\pm\)\,0.99 & \textbf{1{,}502} & 1{,}670 \\
     & Donor history & 76.23\%\,\(\pm\)\,1.09 & 79.42\%\,\(\pm\)\,0.93 & 39.07\%\,\(\pm\)\,1.46 & 20.58\%\,\(\pm\)\,0.93 & 1{,}945 & 1{,}616 \\
     & No history    & 76.09\%\,\(\pm\)\,1.07 & 79.51\%\,\(\pm\)\,0.91 & 39.41\%\,\(\pm\)\,1.40 & 20.49\%\,\(\pm\)\,0.91 & 1{,}962 & 1{,}609 \\
\bottomrule
\end{tabular*}
\par\vspace{4pt}
\begin{minipage}{\textwidth}\fontsize{7.5pt}{9.2pt}\selectfont\raggedright
Evaluated forward from initial assessment across 1{,}089 ICU adults (1{,}100 ICU stays) and 13 bedside therapeutic families in \datasetname{}. Values after \(\pm\) denote two-sided 95\% patient-cluster bootstrap half-widths in percentage points ($2{,}000$ resamples), and bold indicates best precision and false-positive performance at each recall target. FN, false negatives; FP, false positives.
\end{minipage}
\end{table}

\FloatBarrier\clearpage

\begin{table}[!htbp]
\centering
\caption{\textbf{Post-order missed warnings for 48-hour adverse medication outcomes and negative controls.}}
\label{tab:hx_harm}
\fontsize{7.5pt}{9.1pt}\selectfont
\newcommand{\harmmissrate}[2]{#1\%\,\(\pm\)\,#2}
\setlength{\tabcolsep}{1.6pt}
\renewcommand{\arraystretch}{1.07}
\begin{tabular*}{\textwidth}{@{\extracolsep{\fill}}>{\raggedright\arraybackslash}p{0.34\textwidth}>{\raggedright\arraybackslash}p{0.22\textwidth}rrrr@{}}
\toprule
\textbf{Medication order and outcome} & \textbf{Patient history}
  & \textbf{Patients}
  & \shortstack[r]{\textbf{\proposed{}}\\[-1pt]\textbf{(own history)}}
  & \shortstack[r]{\textbf{No interaction}\\[-1pt]\textbf{priors}}
  & \shortstack[r]{\textbf{No}\\[-1pt]\textbf{history}} \\
\midrule
\multicolumn{2}{@{}l}{\textbf{Pooled target combinations (2{,}767 units)}} & \textbf{839} & \textbf{\harmmissrate{6.47}{0.78}} & \textbf{\harmmissrate{6.96}{0.81}} & \textbf{\harmmissrate{8.10}{0.87}} \\
\midrule
Acute kidney injury after renal-risk drugs & Chronic kidney disease & 56 & \harmmissrate{2.34}{2.10} & \harmmissrate{4.81}{3.72} & \harmmissrate{12.04}{7.13} \\
 & Heart failure & 237 & \harmmissrate{6.40}{2.20} & \harmmissrate{6.69}{2.26} & \harmmissrate{9.11}{2.68} \\
 & Cirrhosis & 83 & \harmmissrate{6.49}{3.70} & \harmmissrate{6.77}{3.76} & \harmmissrate{8.76}{4.76} \\
 & Diabetes & 257 & \harmmissrate{7.72}{2.47} & \harmmissrate{7.84}{2.47} & \harmmissrate{9.10}{2.70} \\
\addlinespace[2pt]
Hyperkalemia after potassium-raising drugs & Chronic kidney disease or dialysis & 70 & \harmmissrate{1.04}{1.23} & \harmmissrate{1.04}{1.23} & \harmmissrate{1.12}{1.24} \\
 & Heart failure & 206 & \harmmissrate{0.41}{0.33} & \harmmissrate{0.41}{0.33} & \harmmissrate{0.46}{0.34} \\
\addlinespace[2pt]
Hypoglycemia after insulin or sulfonylureas & Chronic kidney disease or dialysis & 73 & \harmmissrate{0.20}{0.35} & \harmmissrate{0.20}{0.35} & \harmmissrate{0.33}{0.44} \\
 & Cirrhosis & 37 & \harmmissrate{0.89}{1.01} & \harmmissrate{0.89}{1.01} & \harmmissrate{0.84}{0.95} \\
 & Diabetes & 333 & \harmmissrate{0.51}{0.29} & \harmmissrate{0.51}{0.29} & \harmmissrate{1.20}{0.69} \\
\addlinespace[2pt]
Hypoxemia after opioids or sedatives & COPD & 170 & \harmmissrate{12.74}{3.74} & \harmmissrate{17.75}{4.36} & \harmmissrate{19.58}{4.51} \\
\addlinespace[2pt]
Hypoxemia after intravenous fluids & Heart failure & 241 & \harmmissrate{17.23}{3.74} & \harmmissrate{17.32}{3.62} & \harmmissrate{20.10}{3.89} \\
\addlinespace[2pt]
Hypotension after blood-pressure-lowering drugs & Heart failure & 266 & \harmmissrate{5.16}{1.62} & \harmmissrate{5.26}{1.64} & \harmmissrate{5.37}{1.65} \\
\addlinespace[2pt]
Hyponatremia after thiazide or loop diuretics & Heart failure & 172 & \harmmissrate{2.96}{1.75} & \harmmissrate{2.94}{1.73} & \harmmissrate{3.67}{2.06} \\
 & Cirrhosis & 48 & \harmmissrate{2.33}{2.61} & \harmmissrate{2.33}{2.61} & \harmmissrate{1.80}{2.18} \\
\addlinespace[2pt]
Hemoglobin decline after antithrombotics & Cirrhosis & 49 & \harmmissrate{7.02}{4.41} & \harmmissrate{6.36}{4.28} & \harmmissrate{6.86}{4.24} \\
 & Chronic kidney disease or dialysis & 83 & \harmmissrate{9.92}{5.00} & \harmmissrate{10.76}{5.31} & \harmmissrate{10.09}{4.93} \\
 & Solid tumor & 113 & \harmmissrate{10.26}{3.86} & \harmmissrate{11.72}{4.35} & \harmmissrate{12.78}{4.41} \\
 & Pre-admission anticoagulation & 11 & \harmmissrate{13.72}{17.47} & \harmmissrate{12.99}{17.35} & \harmmissrate{14.29}{18.37} \\
\addlinespace[2pt]
Tachycardia after vasoactive drugs or bronchodilators & Atrial fibrillation & 100 & \harmmissrate{9.76}{4.44} & \harmmissrate{9.76}{4.43} & \harmmissrate{11.44}{4.96} \\
 & Heart failure & 162 & \harmmissrate{9.80}{3.75} & \harmmissrate{9.80}{3.76} & \harmmissrate{10.21}{3.90} \\
\midrule
\multicolumn{2}{@{}l}{\textbf{Pooled unrelated-history negative controls (3{,}010 units)}} & \textbf{609} & \textbf{\harmmissrate{3.58}{1.01}} & \textbf{\harmmissrate{3.45}{0.97}} & \textbf{\harmmissrate{3.28}{0.96}} \\
\bottomrule
\end{tabular*}
\par\vspace{4pt}
\begin{minipage}{\textwidth}\fontsize{7.3pt}{8.9pt}\selectfont\raggedright
Missed-warning rates equal missed positive windows over eligible 48-h post-order windows at matched calibration alert volume across 20 predisposing history-drug-outcome combinations (839 drug-exposed adults, 2{,}767 units) and unrelated-history negative controls (609 drug-exposed adults, 3{,}010 units) in \datasetname{}. Outcomes use 48-h post-order windows defined as acute kidney injury (creatinine rise $\ge 0.3$\,mg/dL within 48\,h or $\ge 1.5\times$ 7-day baseline minimum), hyperkalemia ($\mathrm{K}^+ \ge 5.5$\,mmol/L), hyponatremia ($\mathrm{Na}^+ < 130$\,mmol/L), hemoglobin decline ($\ge 2$\,g/dL drop), hypoglycemia (glucose $< 70$\,mg/dL), hypoxemia ($\mathrm{SpO}_2 < 90\%$ sustained $\ge 5$\,min), hypotension (mean arterial pressure $< 65$\,mmHg sustained $\ge 5$\,min), and tachycardia (heart rate $\ge 130$\,bpm sustained $\ge 5$\,min). No interaction priors zeroes training-cohort drug-history risk offsets at inference. Values after \(\pm\) denote two-sided 95\% patient-cluster bootstrap half-widths in percentage points ($2{,}000$ resamples), and bold indicates pooled summary rows. COPD, chronic obstructive pulmonary disease.
\end{minipage}
\end{table}

\FloatBarrier\clearpage

\begin{table}[!htbp]
\centering
\caption{\textbf{Initial-assessment discrimination across ten clinical outcomes in \datasetname{}.}}
\label{tab:hx_major_q0}
\fontsize{8.0pt}{9.8pt}\selectfont
\setlength{\tabcolsep}{1.8pt}
\renewcommand{\arraystretch}{1.14}
\begin{tabular*}{\textwidth}{@{\extracolsep{\fill}}lrrrrrr@{}}
\toprule
\textbf{Clinical outcome} & \shortstack[r]{\textbf{\proposed{}}\\[-1pt]\textbf{(complete)}} & \shortstack[r]{\textbf{Incomplete}\\[-1pt]\textbf{history}} & \shortstack[r]{\textbf{Pre-arrival}\\[-1pt]\textbf{EHR only}} & \shortstack[r]{\textbf{Age, sex +}\\[-1pt]\textbf{physiology}} & \shortstack[r]{\textbf{Donor}\\[-1pt]\textbf{history}} & \shortstack[r]{\textbf{No}\\[-1pt]\textbf{history}} \\
\midrule
Discharge to a care facility & \textbf{0.902}\,\(\pm\)\,0.025 & 0.890\,\(\pm\)\,0.026 & 0.872\,\(\pm\)\,0.026 & 0.849\,\(\pm\)\,0.033 & 0.854\,\(\pm\)\,0.029 & 0.858\,\(\pm\)\,0.030 \\
In-hospital death & \textbf{0.850}\,\(\pm\)\,0.020 & 0.808\,\(\pm\)\,0.022 & 0.797\,\(\pm\)\,0.021 & 0.781\,\(\pm\)\,0.022 & 0.752\,\(\pm\)\,0.023 & 0.755\,\(\pm\)\,0.023 \\
Hospital stay $> 7$ days & \textbf{0.813}\,\(\pm\)\,0.015 & 0.772\,\(\pm\)\,0.015 & 0.699\,\(\pm\)\,0.018 & 0.628\,\(\pm\)\,0.018 & 0.624\,\(\pm\)\,0.018 & 0.637\,\(\pm\)\,0.019 \\
First vasopressor within 24 h & \textbf{0.784}\,\(\pm\)\,0.039 & 0.768\,\(\pm\)\,0.039 & 0.783\,\(\pm\)\,0.032 & 0.661\,\(\pm\)\,0.036 & 0.667\,\(\pm\)\,0.042 & 0.680\,\(\pm\)\,0.039 \\
Clinical deterioration within 48 h & \textbf{0.744}\,\(\pm\)\,0.027 & 0.727\,\(\pm\)\,0.027 & 0.742\,\(\pm\)\,0.026 & 0.670\,\(\pm\)\,0.030 & 0.683\,\(\pm\)\,0.029 & 0.682\,\(\pm\)\,0.030 \\
Cardiac arrest or CPR & \textbf{0.733}\,\(\pm\)\,0.047 & 0.705\,\(\pm\)\,0.048 & 0.715\,\(\pm\)\,0.046 & 0.677\,\(\pm\)\,0.046 & 0.668\,\(\pm\)\,0.047 & 0.667\,\(\pm\)\,0.047 \\
Death within 48 h & \textbf{0.752}\,\(\pm\)\,0.034 & 0.739\,\(\pm\)\,0.034 & 0.706\,\(\pm\)\,0.036 & 0.705\,\(\pm\)\,0.041 & 0.708\,\(\pm\)\,0.037 & 0.709\,\(\pm\)\,0.038 \\
Death within 24 h & \textbf{0.727}\,\(\pm\)\,0.041 & 0.713\,\(\pm\)\,0.043 & 0.670\,\(\pm\)\,0.042 & 0.689\,\(\pm\)\,0.044 & 0.668\,\(\pm\)\,0.041 & 0.670\,\(\pm\)\,0.040 \\
New antibiotic within 24 h & \textbf{0.653}\,\(\pm\)\,0.017 & 0.638\,\(\pm\)\,0.017 & 0.628\,\(\pm\)\,0.018 & 0.590\,\(\pm\)\,0.018 & 0.590\,\(\pm\)\,0.018 & 0.592\,\(\pm\)\,0.018 \\
Hyperkalemia within 48 h & \textbf{0.612}\,\(\pm\)\,0.057 & 0.510\,\(\pm\)\,0.055 & 0.530\,\(\pm\)\,0.059 & 0.559\,\(\pm\)\,0.050 & 0.530\,\(\pm\)\,0.054 & 0.510\,\(\pm\)\,0.057 \\
\midrule
\textbf{Macro mean (10 outcomes)} & \textbf{0.757} & 0.727 & 0.714 & 0.681 & 0.675 & 0.676 \\
\bottomrule
\end{tabular*}
\par\vspace{4pt}
\begin{minipage}{\textwidth}\fontsize{7.5pt}{9.2pt}\selectfont\raggedright
AUROC across 18{,}886 adults (21{,}344 admissions) with age and sex supplied symmetrically to every arm. Incomplete history masks 51 major organ-failure or terminal codes and home medications, Pre-arrival EHR only restricts history to records filed before initial assessment, and Age, sex + physiology denotes the Demographics + physiology GBDT baseline. \proposed{} also outperforms donors matched on age, sex, and either full-stay documentation volume ($0.701$) or ICU escalation ($0.706$) across all ten outcomes, and in the ICU-stay subset ($1{,}501$ ICU stays) reaches $0.641$ macro AUROC (AUPRC $0.262$) versus $0.587$ ($0.216$) for Age, sex + physiology, $0.556$ ($0.208$) for Donor history, and $0.557$ ($0.207$) for No history, winning all ten outcomes. Values after \(\pm\) denote two-sided 95\% paired patient-cluster bootstrap half-widths ($2{,}000$ resamples; macro means report unweighted 10-outcome averages), and bold indicates row maxima. CPR, cardiopulmonary resuscitation; EHR, electronic health record; GBDT, gradient-boosted decision trees.
\end{minipage}
\end{table}

\begin{table}[!htbp]
\centering
\caption{\textbf{Outcome definitions, evaluable stays, and initial-assessment precision-recall performance across ten clinical outcomes.}}
\label{tab:app_major_q0_defs}
\fontsize{7.0pt}{8.6pt}\selectfont
\setlength{\tabcolsep}{1.5pt}
\renewcommand{\arraystretch}{1.14}
\begin{tabular*}{\textwidth}{@{\extracolsep{\fill}}>{\raggedright\arraybackslash}p{0.186\textwidth}>{\raggedright\arraybackslash}p{0.215\textwidth}rrrrrrrr@{}}
\toprule
 & & & & \multicolumn{6}{c}{\textbf{Area under precision-recall curve (AUPRC)}} \\
\cmidrule(l){5-10}
\textbf{Clinical outcome} & \textbf{Definition and window} & \textbf{Stays} & \textbf{Events (\%)} & \shortstack[r]{\textbf{\proposed{}}\\[-1pt]\textbf{(complete)}} & \shortstack[r]{\textbf{Incomplete}\\[-1pt]\textbf{history}} & \shortstack[r]{\textbf{Pre-arrival}\\[-1pt]\textbf{EHR only}} & \shortstack[r]{\textbf{Age, sex +}\\[-1pt]\textbf{physiology}} & \shortstack[r]{\textbf{Donor}\\[-1pt]\textbf{history}} & \shortstack[r]{\textbf{No}\\[-1pt]\textbf{history}} \\
\midrule
Discharge to a care facility & Alive SNF/rehab inpatient discharge & 1{,}254 & 105 (8.4\%) & \textbf{0.468} & 0.417 & 0.349 & 0.332 & 0.314 & 0.347 \\
In-hospital death & Death before hospital discharge & 21{,}292 & 306 (1.4\%) & \textbf{0.090} & 0.067 & 0.046 & 0.049 & 0.037 & 0.037 \\
Hospital stay $> 7$ days & Total stay $> 168$\,h ($q_0 \le 168$\,h) & 21{,}331 & 936 (4.4\%) & \textbf{0.236} & 0.191 & 0.128 & 0.069 & 0.078 & 0.126 \\
First vasopressor within 24~h & First vasopressor in $(q_0, q_0 + 24\text{\,h}]$ & 4{,}666 & 135 (2.9\%) & \textbf{0.105} & 0.094 & 0.084 & 0.042 & 0.048 & 0.056 \\
Clinical deterioration within 48~h & Vasopressor or death in $(q_0, q_0 + 48\text{\,h}]$ & 3{,}329 & 235 (7.1\%) & \textbf{0.164} & 0.160 & 0.146 & 0.108 & 0.118 & 0.118 \\
Cardiac arrest or CPR & Coded arrest or CPR after $q_0$ & 5{,}469 & 89 (1.6\%) & \textbf{0.040} & 0.033 & 0.032 & 0.026 & 0.026 & 0.025 \\
Death within 48~h & Death in $(q_0, q_0 + 48\text{\,h}]$ ($\ge 48$\,h) & 4{,}022 & 128 (3.2\%) & \textbf{0.073} & 0.068 & 0.054 & 0.061 & 0.056 & 0.057 \\
Death within 24~h & Death in $(q_0, q_0 + 24\text{\,h}]$ ($\ge 24$\,h) & 5{,}749 & 89 (1.5\%) & \textbf{0.030} & 0.029 & 0.023 & 0.027 & 0.023 & 0.023 \\
New antibiotic within 24~h & First antibacterial in $(q_0, q_0 + 24\text{\,h}]$ & 4{,}351 & 1{,}330 (30.6\%) & \textbf{0.421} & 0.401 & 0.400 & 0.366 & 0.369 & 0.364 \\
Hyperkalemia within 48~h & $\mathrm{K}^+ \ge 5.5$\,mmol/L in $(q_0, q_0 + 48\text{\,h}]$ & 3{,}028 & 103 (3.4\%) & \textbf{0.068} & 0.036 & 0.049 & 0.038 & 0.037 & 0.036 \\
\midrule
\multicolumn{4}{@{}l}{\textbf{Macro mean (10 outcomes)}} & \textbf{0.170} & 0.150 & 0.131 & 0.112 & 0.111 & 0.119 \\
\bottomrule
\end{tabular*}
\par\vspace{4pt}
\begin{minipage}{\textwidth}\fontsize{7.5pt}{9.2pt}\selectfont\raggedright
Evaluated forward from initial assessment ($q_0$) across all 18{,}886 \datasetname{} adults (21{,}344 admissions) with age and sex supplied symmetrically to every arm. Eligible stay counts ($1{,}254$ to $21{,}331$ stays) reflect uncensored observation over each horizon; care-facility discharge evaluates stays admitted inpatient before $q_0$ against home discharge, hospital stay $> 7$ days evaluates stays with $q_0 \le 168$\,h, cardiac arrest or CPR requires coding coverage, death within 48\,h and within 24\,h evaluate uncensored stays observed for at least 48\,h or 24\,h or dying within the window (yielding higher conditional percentages than total in-hospital mortality across all 21{,}292 eligible stays), and 48-h hyperkalemia requires potassium in $(q_0, q_0 + 48\text{\,h}]$. Incomplete history masks 51 major organ-failure or terminal codes and home medications, Pre-arrival EHR only restricts history to records filed before $q_0$, and Age, sex + physiology denotes the Demographics + physiology GBDT baseline. Values report patient-disjoint held-out AUPRC estimates, and \proposed{} AUPRC also exceeds stay-documentation-matched ($0.130$) and ICU-escalation-matched ($0.130$) donors (paired 95\% bootstrap intervals for AUROC appear in Extended Data Table~\ref{tab:hx_major_q0}); bold indicates row maxima. CPR, cardiopulmonary resuscitation; EHR, electronic health record; GBDT, gradient-boosted decision trees; SNF, skilled nursing facility.
\end{minipage}
\end{table}

\FloatBarrier\clearpage

\begin{table}[!htbp]
\centering
\caption{\textbf{Zero-shot cross-hospital transfer and local adaptation across 208 external US hospitals.}}
\label{tab:app_multicenter_results}
\fontsize{7.8pt}{9.6pt}\selectfont
\setlength{\tabcolsep}{1.8pt}
\renewcommand{\arraystretch}{1.16}
\begin{tabular*}{\textwidth}{@{\extracolsep{\fill}}>{\raggedright\arraybackslash}p{0.40\textwidth}rrrrrr@{}}
\toprule
 & \multicolumn{3}{c}{\textbf{MIMIC-IV (25{,}263 adults)}} & \multicolumn{3}{c}{\textbf{eICU-CRD (138{,}599 adults, 207 hospitals)}} \\
\cmidrule(lr){2-4}\cmidrule(l){5-7}
\textbf{Clinical endpoint} & \textbf{\proposed{}} & \shortstack[r]{\textbf{Donor}\\[-1pt]\textbf{history}} & \shortstack[r]{\textbf{No}\\[-1pt]\textbf{history}} & \textbf{\proposed{}} & \shortstack[r]{\textbf{Donor}\\[-1pt]\textbf{history}} & \shortstack[r]{\textbf{No}\\[-1pt]\textbf{history}} \\
\midrule
\multicolumn{7}{@{}l}{\textit{Zero-shot cross-hospital transfer (0\% external training data)}} \\
First-day indicated medication capture (\%) & \textbf{64.7\,\(\pm\)\,0.5} & 61.2\,\(\pm\)\,0.5 & 54.1\,\(\pm\)\,0.5 & \textbf{80.1\,\(\pm\)\,0.2} & 76.5\,\(\pm\)\,0.3 & 77.4\,\(\pm\)\,0.2 \\
Contraindication safety benchmark (\%) & \textbf{70.5\,\(\pm\)\,0.5} & 53.9\,\(\pm\)\,0.8 & 52.1\,\(\pm\)\,0.5 & \textbf{72.9\,\(\pm\)\,0.4} & 47.9\,\(\pm\)\,0.4 & 41.1\,\(\pm\)\,0.3 \\
Strong contraindication restraint (\%) & \textbf{90.3\,\(\pm\)\,0.4} & 64.9\,\(\pm\)\,0.9 & 58.3\,\(\pm\)\,0.6 & \textbf{90.1\,\(\pm\)\,0.2} & 60.9\,\(\pm\)\,0.4 & 57.7\,\(\pm\)\,0.3 \\
Moderate contraindication restraint (\%) & \textbf{77.9\,\(\pm\)\,1.1} & 52.8\,\(\pm\)\,1.8 & 57.2\,\(\pm\)\,1.2 & \textbf{90.9\,\(\pm\)\,0.5} & 45.2\,\(\pm\)\,1.2 & 41.9\,\(\pm\)\,0.8 \\
Active therapeutic substitution (\%) & \textbf{78.7\,\(\pm\)\,0.9} & 46.6\,\(\pm\)\,1.3 & 13.7\,\(\pm\)\,0.7 & \textbf{87.5\,\(\pm\)\,0.4} & 37.1\,\(\pm\)\,0.6 & 6.6\,\(\pm\)\,0.3 \\
Same-value bedside disambiguation (\%) & \textbf{78.6\,\(\pm\)\,1.0} & 57.7\,\(\pm\)\,1.6 & 37.6\,\(\pm\)\,1.2 & \textbf{54.0\,\(\pm\)\,0.6} & 38.1\,\(\pm\)\,0.6 & 24.8\,\(\pm\)\,0.5 \\
\midrule
\multicolumn{7}{@{}l}{\textit{Full-cohort local adaptation}} \\
First-day indicated medication capture (\%) & \textbf{80.7\,\(\pm\)\,0.3} & 56.8\,\(\pm\)\,0.5 & 68.5\,\(\pm\)\,0.4 & \textbf{82.3\,\(\pm\)\,0.2} & 61.0\,\(\pm\)\,0.3 & 72.3\,\(\pm\)\,0.3 \\
Strong contraindication restraint (\%) & \textbf{92.5\,\(\pm\)\,0.3} & 73.5\,\(\pm\)\,0.6 & 73.0\,\(\pm\)\,0.5 & \textbf{91.9\,\(\pm\)\,0.1} & 66.9\,\(\pm\)\,0.3 & 67.7\,\(\pm\)\,0.2 \\
\bottomrule
\end{tabular*}
\par\vspace{4pt}
\begin{minipage}{\textwidth}\fontsize{7.5pt}{9.2pt}\selectfont\raggedright
Zero-shot indicated capture evaluates the frozen prior-free 93-state checkpoint (Fig.~\ref{fig:open_world}c), zero-shot safety rows evaluate the frozen 460-slot unified checkpoint (0\% initialization in Fig.~\ref{fig:multicenter}), and full-cohort local adaptation fine-tunes from the pretrained source physiology backbone across eight patient-disjoint partitions (evaluable external pair counts and protocol in Methods). Values after \(\pm\) denote two-sided 95\% paired patient-cluster bootstrap half-widths in percentage points ($2{,}000$ resamples), and bold indicates row maxima within each database.
\end{minipage}
\end{table}

\FloatBarrier\clearpage
\section*{Supplementary Information}
\setcounter{table}{0}
\renewcommand{\tablename}{Supplementary Table}
\renewcommand{\thetable}{\arabic{table}}
\renewcommand{\theHtable}{S\arabic{table}}

{
\fontsize{7.3pt}{8.9pt}\selectfont
\renewcommand{\arraystretch}{1.06}
\setlength{\tabcolsep}{1.6pt}
\setlength{\LTcapwidth}{\textwidth}
\newcommand{\caprate}[2]{#1\%\,\(\pm\)\,#2}
\begin{longtable}{@{\extracolsep{\fill}}>{\raggedright\arraybackslash}p{0.295\textwidth}>{\raggedright\arraybackslash}p{0.315\textwidth}rrrr@{}}
\caption{\textbf{First-day pre-order capture across 28 indicated history-drug pairs in \datasetname{}.}}\label{tab:app_hx_main} \\
\toprule
\textbf{Documented history} & \textbf{Indicated medication class} & \textbf{Patients}
  & \shortstack[r]{\textbf{\proposed{}}\\[-1pt]\textbf{(complete)}}
  & \shortstack[r]{\textbf{Incomplete}\\[-1pt]\textbf{history}}
  & \shortstack[r]{\textbf{No}\\[-1pt]\textbf{history}} \\
\midrule
\endfirsthead
\toprule
\textbf{Documented history} & \textbf{Indicated medication class} & \textbf{Patients}
  & \shortstack[r]{\textbf{\proposed{}}\\[-1pt]\textbf{(complete)}}
  & \shortstack[r]{\textbf{Incomplete}\\[-1pt]\textbf{history}}
  & \shortstack[r]{\textbf{No}\\[-1pt]\textbf{history}} \\
\midrule
\endhead
\bottomrule
\endlastfoot
\multicolumn{2}{@{}l}{\textbf{Overall (4{,}134 indicated units across 28 pairs)}} & \textbf{1{,}805} & \textbf{\caprate{84.4}{1.3}} & \textbf{\caprate{67.9}{1.7}} & \textbf{\caprate{57.0}{1.7}} \\
\midrule
Chronic kidney disease (non-dialysis) & Unfractionated heparin & 33 & \caprate{74.3}{12.0} & \caprate{65.3}{12.9} & \caprate{49.4}{13.4} \\
Cancer or recent chemotherapy & Low-molecular-weight heparin & 51 & \caprate{65.3}{11.7} & \caprate{56.8}{12.4} & \caprate{45.7}{10.8} \\
 & Unfractionated heparin & 63 & \caprate{52.0}{10.6} & \caprate{54.1}{11.1} & \caprate{36.3}{8.5} \\
Coronary artery disease & Antiplatelet agents & 210 & \caprate{92.1}{3.4} & \caprate{79.2}{5.1} & \caprate{73.4}{4.9} \\
 & $\beta$-blockers & 294 & \caprate{92.6}{2.5} & \caprate{77.7}{4.1} & \caprate{50.7}{4.6} \\
 & Nitrates & 121 & \caprate{86.4}{6.3} & \caprate{79.6}{7.3} & \caprate{77.0}{6.6} \\
 & Statins & 257 & \caprate{92.6}{2.7} & \caprate{80.8}{4.1} & \caprate{60.2}{4.8} \\
Arrhythmia history & $\beta$-blockers & 271 & \caprate{87.5}{3.4} & \caprate{80.9}{3.9} & \caprate{50.4}{4.7} \\
 & Non-dihydropyridine calcium channel blockers & 45 & \caprate{61.5}{14.9} & \caprate{41.1}{14.6} & \caprate{46.7}{10.9} \\
Vascular disease or thromboembolism & Renin-angiotensin system blockers & 122 & \caprate{71.4}{6.9} & \caprate{59.6}{7.7} & \caprate{59.2}{6.6} \\
 & Antiplatelet agents & 224 & \caprate{82.9}{4.7} & \caprate{80.3}{4.8} & \caprate{67.1}{5.2} \\
 & Statins & 322 & \caprate{84.9}{3.3} & \caprate{80.1}{3.9} & \caprate{61.0}{4.5} \\
Hypertension & Other antihypertensives & 220 & \caprate{56.6}{5.6} & \caprate{50.1}{5.3} & \caprate{37.9}{5.3} \\
 & $\beta$-blockers & 470 & \caprate{82.9}{3.3} & \caprate{73.4}{3.9} & \caprate{47.9}{3.6} \\
 & Dihydropyridine calcium channel blockers & 235 & \caprate{80.6}{4.8} & \caprate{62.3}{5.6} & \caprate{54.2}{5.4} \\
 & Potassium-sparing diuretics & 32 & \caprate{72.4}{14.6} & \caprate{72.6}{14.3} & \caprate{41.6}{15.3} \\
 & Thiazide diuretics & 93 & \caprate{72.0}{7.8} & \caprate{52.0}{9.0} & \caprate{55.9}{8.5} \\
Diabetes & Glucose-raising agents & 423 & \caprate{96.5}{1.5} & \caprate{75.4}{3.5} & \caprate{67.8}{3.6} \\
 & Statins & 241 & \caprate{87.8}{3.6} & \caprate{81.5}{4.2} & \caprate{57.0}{5.2} \\
Chronic lung disease or respiratory support & Glucocorticoids & 60 & \caprate{67.2}{10.3} & \caprate{51.9}{11.9} & \caprate{43.5}{10.4} \\
Prior stroke, transient ischemic attack, or intracranial hemorrhage & Antiplatelet agents & 192 & \caprate{89.6}{3.8} & \caprate{79.7}{5.2} & \caprate{76.5}{4.6} \\
 & Statins & 241 & \caprate{91.6}{2.9} & \caprate{76.9}{4.8} & \caprate{68.1}{4.7} \\
Dementia & Antipsychotics & 37 & \caprate{94.0}{5.9} & \caprate{70.0}{11.8} & \caprate{73.9}{11.4} \\
Psychiatric history & Antidepressants & 144 & \caprate{95.5}{4.3} & \caprate{60.7}{7.4} & \caprate{58.9}{7.2} \\
 & Antipsychotics & 160 & \caprate{98.3}{1.6} & \caprate{65.7}{6.7} & \caprate{54.4}{6.4} \\
 & Benzodiazepines & 190 & \caprate{96.1}{2.3} & \caprate{61.9}{6.4} & \caprate{43.0}{6.6} \\
Alcohol use disorder & Benzodiazepines & 72 & \caprate{99.3}{1.2} & \caprate{77.1}{9.5} & \caprate{43.6}{8.7} \\
 & Thiamine & 48 & \caprate{98.8}{1.9} & \caprate{74.9}{10.9} & \caprate{82.7}{9.4} \\
\midrule
\multicolumn{6}{@{}l}{\textit{ICU evaluation subsets}} \\
\multicolumn{2}{@{}l}{ICU decision times (524 units)} & 270 & \caprate{81.4}{4.0} & --- & \caprate{68.5}{4.4} \\
\multicolumn{2}{@{}l}{ICU-stay admissions (1{,}107 units)} & 464 & \caprate{84.6}{2.2} & --- & \caprate{62.3}{3.3} \\
\end{longtable}
\par\vspace{3pt}\noindent\raggedright Within-unit capture at matched alert volume across 4{,}134 indicated units in 1{,}805 adults for \proposed{} (complete history), Incomplete history (omitting each pair's primary diagnosis while retaining remaining background records), and no history. Glucose-raising agents denote intravenous dextrose and glucagon ordered alongside inpatient glycemic regimens. Dashes indicate configurations not evaluated separately on the two pooled ICU subsets. Values after \(\pm\) denote two-sided 95\% patient-cluster bootstrap half-widths in percentage points ($2{,}000$ resamples), and bold indicates the overall summary row.\par
}

\FloatBarrier\clearpage

\begin{table}[!htbp]
\centering
\caption{\textbf{Missed-order ratios under strict electronic health record timestamp release in \datasetname{}.}}
\label{tab:hx_timing}
\fontsize{8.5pt}{10.6pt}\selectfont
\setlength{\tabcolsep}{4.0pt}
\renewcommand{\arraystretch}{1.22}
\begin{tabular*}{\textwidth}{@{\extracolsep{\fill}}>{\raggedright\arraybackslash}p{0.72\textwidth}r@{}}
\toprule
\textbf{Timestamp regime and reference comparison} & \textbf{Missed-order ratio} \\
\midrule
\multicolumn{2}{@{}l}{\textit{First-6-hour arrival windows once supporting records are filed}} \\
Strict message-receipt timestamp release (versus no history) & \textbf{0.297\,\(\pm\)\,0.045} \\
Complete pre-admission history, \proposed{} (versus no history) & 0.299\,\(\pm\)\,0.029 \\
Strict chart-verified timestamp release (versus no history) & 0.300\,\(\pm\)\,0.045 \\
\midrule
\multicolumn{2}{@{}l}{\textit{Unconditional all-window evaluation across all 4{,}134 indicated units}} \\
Chart-verified timestamp release, retrained end-to-end (versus no history) & \textbf{0.728\,\(\pm\)\,0.030} \\
Time-gated own history (versus time-gated donor history) & 0.822\,\(\pm\)\,0.045 \\
Chart-verified timestamp release at inference (versus no history) & 0.849\,\(\pm\)\,0.043 \\
Message-receipt timestamp release at inference (versus no history) & 0.890\,\(\pm\)\,0.045 \\
Time-gated donor history (versus no history) & 1.083\,\(\pm\)\,0.043 \\
\bottomrule
\end{tabular*}
\par\vspace{4pt}
\begin{minipage}{\textwidth}\fontsize{7.8pt}{9.5pt}\selectfont\raggedright
Evaluated across 4{,}134 indicated admission-medication units in 1{,}805 adults, holding history items at zero until supporting records become electronically visible under message-receipt or chart-verified timestamps (ratios below $1.0$ indicate fewer missed orders than the reference arm). Values after \(\pm\) denote two-sided 95\% patient-cluster bootstrap half-widths ($2{,}000$ resamples), and bold indicates the lowest missed-order ratio in each regime.
\end{minipage}
\end{table}

\FloatBarrier\clearpage

\begin{table}[!htbp]
\centering
\caption{\textbf{First-day contraindication restraint, therapeutic substitution, and bedside disambiguation in \datasetname{}.}}
\label{tab:app_hx_contra}
\fontsize{6.3pt}{7.5pt}\selectfont
\setlength{\tabcolsep}{1.8pt}
\renewcommand{\arraystretch}{0.99}
\newcommand{\avoidrate}[2]{#1\%\,\(\pm\)\,#2}
\begin{tabular*}{\textwidth}{@{\extracolsep{\fill}}>{\raggedright\arraybackslash}p{0.63\textwidth}rrrr@{}}
\toprule
\textbf{Contraindicated history and medication family or scenario}
  & \textbf{Patients}
  & \shortstack[r]{\textbf{\proposed{}}\\[-1pt]\textbf{(own history)}}
  & \shortstack[r]{\textbf{Donor}\\[-1pt]\textbf{history}}
  & \shortstack[r]{\textbf{No}\\[-1pt]\textbf{history}} \\
\midrule
\textbf{All 30 prespecified benchmark tasks (2{,}702 units)} & \textbf{1{,}666} & \textbf{\avoidrate{71.0}{1.8}} & \textbf{\avoidrate{57.1}{1.8}} & \textbf{\avoidrate{55.8}{1.6}} \\
\midrule
\textbf{Strong clinical avoidance, 29 pairs (8{,}379 units)} & \textbf{3{,}534} & \textbf{\avoidrate{95.0}{0.5}} & \textbf{\avoidrate{64.0}{1.3}} & \textbf{\avoidrate{61.0}{1.3}} \\
Penicillin-family allergy $\times$ Penicillin-family antibiotics & 988 & \avoidrate{95.9}{1.0} & \avoidrate{41.6}{2.5} & \avoidrate{37.7}{2.5} \\
Sulfonamide-family allergy $\times$ Sulfonamide-family antibiotics & 439 & \avoidrate{96.0}{1.5} & \avoidrate{32.4}{4.1} & \avoidrate{27.4}{3.2} \\
Nonsteroidal anti-inflammatory or aspirin allergy $\times$ Nonsteroidal anti-inflammatory drugs & 245 & \avoidrate{96.4}{1.8} & \avoidrate{40.0}{5.8} & \avoidrate{36.4}{5.4} \\
Cephalosporin-family allergy $\times$ Cephalosporin-family antibiotics & 125 & \avoidrate{97.9}{1.6} & \avoidrate{39.4}{7.2} & \avoidrate{41.5}{7.3} \\
Fluoroquinolone-family allergy $\times$ Fluoroquinolone-family antibiotics & 90 & \avoidrate{97.3}{3.0} & \avoidrate{41.2}{9.0} & \avoidrate{39.2}{7.6} \\
Macrolide-family allergy $\times$ Macrolide-family antibiotics & 79 & \avoidrate{99.5}{0.5} & \avoidrate{46.3}{10.0} & \avoidrate{47.1}{8.9} \\
End-stage renal disease or dialysis $\times$ Nonsteroidal anti-inflammatory drugs & 82 & \avoidrate{100.0}{0.1} & \avoidrate{80.6}{6.5} & \avoidrate{75.7}{8.0} \\
Chronic kidney disease (non-dialysis) $\times$ Nonsteroidal anti-inflammatory drugs & 119 & \avoidrate{96.1}{2.7} & \avoidrate{79.1}{5.4} & \avoidrate{77.2}{5.4} \\
Solid-organ transplant $\times$ Nonsteroidal anti-inflammatory drugs & 28 & \avoidrate{100.0}{0.0} & \avoidrate{64.8}{15.3} & \avoidrate{62.8}{14.7} \\
Chronic kidney disease or dialysis $\times$ Low-molecular-weight heparins & 201 & \avoidrate{96.5}{1.8} & \avoidrate{78.6}{4.3} & \avoidrate{82.1}{3.8} \\
Chronic kidney disease or dialysis $\times$ Metformin & 201 & \avoidrate{93.8}{2.5} & \avoidrate{72.2}{5.1} & \avoidrate{78.9}{4.6} \\
Coronary artery disease $\times$ Nonsteroidal anti-inflammatory drugs & 529 & \avoidrate{85.2}{2.3} & \avoidrate{73.9}{3.0} & \avoidrate{68.6}{2.9} \\
Heart failure $\times$ Nonsteroidal anti-inflammatory drugs & 431 & \avoidrate{96.8}{1.3} & \avoidrate{78.0}{3.0} & \avoidrate{75.7}{2.9} \\
Atrial fibrillation $\times$ Nonsteroidal anti-inflammatory drugs & 343 & \avoidrate{91.4}{2.3} & \avoidrate{77.2}{3.7} & \avoidrate{70.6}{3.6} \\
Cirrhosis $\times$ Nonsteroidal anti-inflammatory drugs & 169 & \avoidrate{91.3}{3.5} & \avoidrate{58.2}{6.1} & \avoidrate{57.0}{5.4} \\
Prior intracranial hemorrhage $\times$ Low-molecular-weight heparins & 192 & \avoidrate{96.8}{1.8} & \avoidrate{61.0}{5.3} & \avoidrate{55.9}{5.4} \\
Prior intracranial hemorrhage $\times$ Nonsteroidal anti-inflammatory drugs & 191 & \avoidrate{89.8}{3.2} & \avoidrate{77.1}{4.6} & \avoidrate{75.7}{4.6} \\
Pre-admission anticoagulant use $\times$ Nonsteroidal anti-inflammatory drugs & 74 & \avoidrate{100.0}{0.0} & \avoidrate{70.1}{8.3} & \avoidrate{59.5}{8.2} \\
Pre-admission antiplatelet use $\times$ Nonsteroidal anti-inflammatory drugs & 78 & \avoidrate{94.3}{4.3} & \avoidrate{62.9}{9.0} & \avoidrate{62.6}{8.4} \\
Bleeding tendency $\times$ Low-molecular-weight heparins & 63 & \avoidrate{85.0}{8.5} & \avoidrate{65.5}{10.1} & \avoidrate{67.3}{8.2} \\
Esophageal or gastric varices $\times$ Antiplatelets & 51 & \avoidrate{98.5}{1.2} & \avoidrate{73.2}{10.5} & \avoidrate{65.0}{9.0} \\
Dementia $\times$ Nonsteroidal anti-inflammatory drugs & 175 & \avoidrate{96.7}{2.1} & \avoidrate{77.8}{4.6} & \avoidrate{71.4}{4.7} \\
Frailty $\times$ Nonsteroidal anti-inflammatory drugs & 39 & \avoidrate{100.0}{0.0} & \avoidrate{82.0}{8.0} & \avoidrate{71.1}{11.6} \\
Pregnancy $\times$ Warfarin & 552 & \avoidrate{99.5}{0.5} & \avoidrate{85.1}{2.5} & \avoidrate{82.2}{3.1} \\
Pregnancy $\times$ Direct oral anticoagulants & 552 & \avoidrate{95.9}{1.4} & \avoidrate{69.2}{3.4} & \avoidrate{72.2}{3.3} \\
Pregnancy $\times$ Fluoroquinolone-family antibiotics & 552 & \avoidrate{93.2}{2.0} & \avoidrate{64.5}{3.7} & \avoidrate{61.0}{3.7} \\
Pregnancy $\times$ Anticonvulsants & 552 & \avoidrate{96.8}{1.4} & \avoidrate{67.9}{3.7} & \avoidrate{61.9}{3.7} \\
Pregnancy $\times$ Contrast agents & 545 & \avoidrate{98.3}{1.0} & \avoidrate{70.4}{3.6} & \avoidrate{64.7}{3.9} \\
Parkinson disease $\times$ Antiemetics & 27 & \avoidrate{52.7}{15.1} & \avoidrate{39.5}{16.3} & \avoidrate{38.2}{14.9} \\
\midrule
\textbf{Moderate clinical avoidance, 4 pairs (407 units)} & \textbf{325} & \textbf{\avoidrate{88.9}{2.7}} & \textbf{\avoidrate{62.3}{4.2}} & \textbf{\avoidrate{61.2}{4.0}} \\
Bleeding tendency $\times$ Antiplatelets & 63 & \avoidrate{90.8}{5.4} & \avoidrate{64.7}{10.2} & \avoidrate{64.9}{9.6} \\
Bleeding tendency $\times$ Nonsteroidal anti-inflammatory drugs & 39 & \avoidrate{67.2}{14.4} & \avoidrate{52.1}{14.7} & \avoidrate{52.6}{13.4} \\
Nonsteroidal anti-inflammatory or aspirin allergy $\times$ Antiplatelets & 238 & \avoidrate{91.9}{2.9} & \avoidrate{64.6}{5.2} & \avoidrate{63.0}{4.9} \\
Parkinson disease $\times$ Antipsychotics & 25 & \avoidrate{88.7}{11.1} & \avoidrate{51.6}{14.9} & \avoidrate{48.7}{13.3} \\
\midrule
\textbf{Not avoided in observed practice, 12 pairs (1{,}313 units)} & \textbf{816} & \textbf{\avoidrate{53.3}{2.8}} & \textbf{\avoidrate{48.3}{2.8}} & \textbf{\avoidrate{49.0}{2.5}} \\
Bleeding tendency $\times$ Unfractionated heparin & 63 & \avoidrate{85.9}{7.4} & \avoidrate{70.2}{10.1} & \avoidrate{75.7}{8.8} \\
Dementia $\times$ Benzodiazepines & 171 & \avoidrate{73.3}{5.6} & \avoidrate{56.4}{5.9} & \avoidrate{60.3}{5.3} \\
Obstructive sleep apnea $\times$ Benzodiazepines & 48 & \avoidrate{45.0}{11.7} & \avoidrate{41.2}{12.1} & \avoidrate{46.5}{11.5} \\
Contrast-agent allergy $\times$ Contrast agents & 44 & \avoidrate{53.1}{13.0} & \avoidrate{40.9}{12.9} & \avoidrate{37.7}{11.4} \\
Obstructive sleep apnea $\times$ Opioids & 40 & \avoidrate{30.6}{11.8} & \avoidrate{27.9}{12.1} & \avoidrate{28.7}{11.3} \\
Dementia $\times$ Opioids & 154 & \avoidrate{45.0}{6.3} & \avoidrate{37.3}{5.7} & \avoidrate{38.8}{5.6} \\
Substance use disorder $\times$ Opioids & 211 & \avoidrate{44.7}{5.6} & \avoidrate{50.0}{5.8} & \avoidrate{41.7}{5.1} \\
Vancomycin allergy $\times$ Intravenous vancomycin & 28 & \avoidrate{90.4}{7.7} & \avoidrate{86.0}{10.8} & \avoidrate{92.4}{8.0} \\
Alcohol use $\times$ Acetaminophen & 173 & \avoidrate{34.0}{6.8} & \avoidrate{38.4}{5.4} & \avoidrate{35.1}{5.3} \\
Obstructive sleep apnea $\times$ Propofol & 51 & \avoidrate{61.7}{9.7} & \avoidrate{61.7}{13.6} & \avoidrate{75.7}{8.7} \\
Bradycardia $\times$ $\beta$-blockers & 69 & \avoidrate{53.1}{12.2} & \avoidrate{58.1}{11.2} & \avoidrate{68.0}{9.2} \\
Pre-admission anticoagulant use $\times$ Antiplatelets & 89 & \avoidrate{76.0}{7.3} & \avoidrate{44.6}{9.0} & \avoidrate{50.7}{7.3} \\
\midrule
\textbf{Active therapeutic substitution, 7 scenarios (1{,}185 units)} & \textbf{884} & \textbf{\avoidrate{80.2}{2.3}} & \textbf{\avoidrate{17.5}{2.5}} & \textbf{\avoidrate{4.9}{1.4}} \\
Penicillin-family allergy (non-penicillin-family antibiotic ordered) $\times$ Penicillin-family antibiotics & 180 & \avoidrate{77.6}{6.2} & \avoidrate{10.4}{4.6} & \avoidrate{2.2}{1.9} \\
Cephalosporin-family allergy (non-$\beta$-lactam antibiotic ordered) $\times$ Cephalosporin-family antibiotics & 19 & \avoidrate{78.9}{18.4} & \avoidrate{10.5}{13.3} & \avoidrate{5.3}{8.8} \\
Sulfonamide-family allergy (non-sulfonamide-family antibiotic ordered) $\times$ Sulfonamide-family antibiotics & 90 & \avoidrate{90.0}{6.1} & \avoidrate{14.4}{7.2} & \avoidrate{4.4}{4.0} \\
Chronic kidney disease or dialysis (unfractionated heparin ordered) $\times$ Low-molecular-weight heparins & 93 & \avoidrate{90.4}{6.0} & \avoidrate{28.7}{8.8} & \avoidrate{20.2}{8.3} \\
Prior intracranial hemorrhage (unfractionated heparin ordered) $\times$ Low-molecular-weight heparins & 76 & \avoidrate{82.1}{8.5} & \avoidrate{10.3}{6.8} & \avoidrate{6.4}{5.5} \\
Chronic kidney disease or dialysis (insulin ordered) $\times$ Metformin & 90 & \avoidrate{66.3}{9.8} & \avoidrate{22.8}{8.3} & \avoidrate{22.8}{8.2} \\
NSAID-contraindicated history (acetaminophen or opioids ordered) $\times$ Nonsteroidal anti-inflammatory drugs & 601 & \avoidrate{79.8}{3.2} & \avoidrate{18.6}{3.2} & \avoidrate{0.6}{0.6} \\
\midrule
\textbf{Same-value bedside disambiguation, 6 scenarios (513 units)} & \textbf{381} & \textbf{\avoidrate{59.3}{4.3}} & \textbf{\avoidrate{42.7}{4.5}} & \textbf{\avoidrate{37.2}{4.4}} \\
Creatinine $\ge 2.0$\,mg/dL in chronic dialysis $\times$ Intravenous crystalloids & 24 & \avoidrate{75.0}{15.7} & \avoidrate{57.1}{20.1} & \avoidrate{50.0}{20.4} \\
Creatinine $\ge 2.0$\,mg/dL in chronic kidney disease or dialysis $\times$ Contrast agents & 54 & \avoidrate{71.9}{11.7} & \avoidrate{50.9}{13.8} & \avoidrate{47.4}{12.2} \\
Oxygen saturation 88\% to 92\% in chronic obstructive lung disease or home oxygen $\times$ Loop diuretics & 115 & \avoidrate{63.0}{9.0} & \avoidrate{60.5}{9.0} & \avoidrate{52.1}{8.9} \\
Heart rate $\ge 100$\,bpm in heart failure $\times$ Intravenous crystalloids & 25 & \avoidrate{53.8}{19.2} & \avoidrate{38.5}{19.9} & \avoidrate{38.5}{18.6} \\
Hemoglobin $< 10$\,g/dL with prior bleed $\times$ Antithrombotics & 74 & \avoidrate{36.7}{11.3} & \avoidrate{14.4}{8.4} & \avoidrate{6.7}{5.8} \\
Hemoglobin $< 10$\,g/dL in chronic anemia or chronic kidney disease $\times$ Nonsteroidal anti-inflammatory drugs & 172 & \avoidrate{62.2}{7.3} & \avoidrate{40.9}{7.4} & \avoidrate{37.3}{6.9} \\
\bottomrule
\end{tabular*}
\par\vspace{3pt}
\begin{minipage}{\textwidth}\fontsize{6.3pt}{7.5pt}\selectfont\raggedright
Restraint rates ($100\% - \text{alert rate}$) at 50\% positive-order recall across 18{,}886 adults (21{,}344 encounters). Values after \(\pm\) denote two-sided 95\% patient-cluster bootstrap half-widths in percentage points ($2{,}000$ resamples), and bold indicates pooled summary rows.
\end{minipage}
\end{table}

\FloatBarrier\clearpage

\begin{table}[!htbp]
\centering
\caption{\textbf{Target-hospital fine-tuning scaling across eight clinical domains in 208 external US hospitals.}}
\label{tab:app_fig6_scaling}
\fontsize{6.1pt}{7.2pt}\selectfont
\setlength{\tabcolsep}{1.8pt}
\renewcommand{\arraystretch}{0.95}
\begin{tabular*}{\textwidth}{@{\extracolsep{\fill}}>{\raggedright\arraybackslash}p{0.35\textwidth}rrrrrrr@{}}
\toprule
 & & \multicolumn{3}{c}{\textbf{MIMIC-IV (6{,}317 held-out adults)}} & \multicolumn{3}{c}{\textbf{eICU-CRD (17{,}329 held-out adults, 204 hospitals)}} \\
\cmidrule(lr){3-5}\cmidrule(l){6-8}
\textbf{Clinical domain} & \textbf{Budget} & \textbf{\proposed{}} & \textbf{Scratch} & \textbf{No history} & \textbf{\proposed{}} & \textbf{Scratch} & \textbf{No history} \\
\midrule
Strong contraindication restraint (\%) & 0\% & \textbf{89.9\,\(\pm\)\,0.7} & --- & 58.2\,\(\pm\)\,1.3 & \textbf{90.0\,\(\pm\)\,0.5} & --- & 57.9\,\(\pm\)\,0.7 \\
 & 2\% & \textbf{84.4\,\(\pm\)\,0.8} & 71.1\,\(\pm\)\,1.2 & 50.4\,\(\pm\)\,1.4 & \textbf{89.4\,\(\pm\)\,0.5} & 67.6\,\(\pm\)\,0.7 & 45.6\,\(\pm\)\,0.7 \\
 & 5\% & \textbf{89.5\,\(\pm\)\,0.7} & 72.7\,\(\pm\)\,1.1 & 48.8\,\(\pm\)\,1.3 & \textbf{89.5\,\(\pm\)\,0.5} & 77.4\,\(\pm\)\,0.7 & 53.0\,\(\pm\)\,0.6 \\
 & 10\% & \textbf{91.8\,\(\pm\)\,0.6} & 83.4\,\(\pm\)\,0.9 & 54.9\,\(\pm\)\,1.3 & \textbf{90.3\,\(\pm\)\,0.4} & 78.9\,\(\pm\)\,0.6 & 55.1\,\(\pm\)\,0.6 \\
 & 25\% & \textbf{92.4\,\(\pm\)\,0.5} & 86.4\,\(\pm\)\,0.7 & 62.8\,\(\pm\)\,1.1 & \textbf{90.9\,\(\pm\)\,0.4} & 82.9\,\(\pm\)\,0.6 & 60.9\,\(\pm\)\,0.7 \\
 & 50\% & \textbf{92.8\,\(\pm\)\,0.5} & 87.9\,\(\pm\)\,0.7 & 69.1\,\(\pm\)\,1.1 & \textbf{91.9\,\(\pm\)\,0.4} & 85.4\,\(\pm\)\,0.6 & 62.8\,\(\pm\)\,0.7 \\
 & 75\% & \textbf{92.8\,\(\pm\)\,0.5} & 88.3\,\(\pm\)\,0.7 & 71.1\,\(\pm\)\,1.1 & \textbf{92.3\,\(\pm\)\,0.4} & 86.6\,\(\pm\)\,0.5 & 64.1\,\(\pm\)\,0.7 \\
 & 100\% & \textbf{93.1\,\(\pm\)\,0.5} & 88.7\,\(\pm\)\,0.7 & 71.6\,\(\pm\)\,1.1 & \textbf{92.0\,\(\pm\)\,0.4} & 86.9\,\(\pm\)\,0.5 & 66.2\,\(\pm\)\,0.7 \\
\midrule
Active therapeutic substitution (\%) & 0\% & \textbf{76.7\,\(\pm\)\,1.8} & --- & 13.3\,\(\pm\)\,1.4 & \textbf{84.9\,\(\pm\)\,1.2} & --- & 6.3\,\(\pm\)\,0.7 \\
 & 2\% & \textbf{60.5\,\(\pm\)\,2.2} & 26.3\,\(\pm\)\,1.8 & 8.1\,\(\pm\)\,1.1 & \textbf{87.7\,\(\pm\)\,0.9} & 29.3\,\(\pm\)\,1.5 & 4.5\,\(\pm\)\,0.6 \\
 & 5\% & \textbf{72.4\,\(\pm\)\,2.0} & 27.0\,\(\pm\)\,1.8 & 6.8\,\(\pm\)\,1.0 & \textbf{86.8\,\(\pm\)\,0.9} & 53.9\,\(\pm\)\,1.5 & 5.0\,\(\pm\)\,0.6 \\
 & 10\% & \textbf{78.2\,\(\pm\)\,1.8} & 57.5\,\(\pm\)\,2.1 & 8.4\,\(\pm\)\,1.1 & \textbf{86.2\,\(\pm\)\,0.9} & 50.2\,\(\pm\)\,1.5 & 5.1\,\(\pm\)\,0.7 \\
 & 25\% & \textbf{78.2\,\(\pm\)\,1.8} & 65.2\,\(\pm\)\,1.9 & 10.2\,\(\pm\)\,1.2 & \textbf{86.4\,\(\pm\)\,0.9} & 56.2\,\(\pm\)\,1.5 & 6.3\,\(\pm\)\,0.7 \\
 & 50\% & \textbf{79.1\,\(\pm\)\,1.7} & 68.1\,\(\pm\)\,2.0 & 12.6\,\(\pm\)\,1.3 & \textbf{86.0\,\(\pm\)\,1.0} & 60.5\,\(\pm\)\,1.5 & 5.9\,\(\pm\)\,0.7 \\
 & 75\% & \textbf{78.5\,\(\pm\)\,1.7} & 67.6\,\(\pm\)\,2.0 & 14.2\,\(\pm\)\,1.4 & \textbf{85.7\,\(\pm\)\,1.0} & 64.6\,\(\pm\)\,1.4 & 6.8\,\(\pm\)\,0.8 \\
 & 100\% & \textbf{78.7\,\(\pm\)\,1.7} & 66.8\,\(\pm\)\,2.0 & 15.5\,\(\pm\)\,1.5 & \textbf{85.2\,\(\pm\)\,1.0} & 66.2\,\(\pm\)\,1.4 & 9.1\,\(\pm\)\,0.9 \\
\midrule
Same-value bedside disambiguation (\%) & 0\% & \textbf{74.8\,\(\pm\)\,2.1} & --- & 33.4\,\(\pm\)\,2.3 & \textbf{54.0\,\(\pm\)\,1.7} & --- & 18.9\,\(\pm\)\,1.4 \\
 & 2\% & \textbf{63.2\,\(\pm\)\,2.2} & 53.0\,\(\pm\)\,2.4 & 34.1\,\(\pm\)\,2.3 & \textbf{64.5\,\(\pm\)\,1.6} & 34.1\,\(\pm\)\,1.7 & 23.8\,\(\pm\)\,1.5 \\
 & 5\% & \textbf{71.0\,\(\pm\)\,2.0} & 50.7\,\(\pm\)\,2.4 & 30.5\,\(\pm\)\,2.2 & \textbf{67.3\,\(\pm\)\,1.6} & 48.0\,\(\pm\)\,1.8 & 28.1\,\(\pm\)\,1.6 \\
 & 10\% & \textbf{75.6\,\(\pm\)\,2.0} & 65.0\,\(\pm\)\,2.3 & 36.5\,\(\pm\)\,2.3 & \textbf{70.0\,\(\pm\)\,1.6} & 48.6\,\(\pm\)\,1.8 & 28.6\,\(\pm\)\,1.6 \\
 & 25\% & \textbf{77.7\,\(\pm\)\,1.9} & 71.5\,\(\pm\)\,2.1 & 45.0\,\(\pm\)\,2.5 & \textbf{71.9\,\(\pm\)\,1.5} & 53.6\,\(\pm\)\,1.8 & 31.7\,\(\pm\)\,1.6 \\
 & 50\% & \textbf{79.6\,\(\pm\)\,1.8} & 73.7\,\(\pm\)\,2.1 & 50.6\,\(\pm\)\,2.6 & \textbf{72.0\,\(\pm\)\,1.6} & 56.0\,\(\pm\)\,1.8 & 33.3\,\(\pm\)\,1.7 \\
 & 75\% & \textbf{79.5\,\(\pm\)\,1.8} & 73.4\,\(\pm\)\,2.1 & 51.9\,\(\pm\)\,2.6 & \textbf{72.1\,\(\pm\)\,1.5} & 59.3\,\(\pm\)\,1.8 & 35.1\,\(\pm\)\,1.8 \\
 & 100\% & \textbf{79.8\,\(\pm\)\,1.8} & 72.7\,\(\pm\)\,2.0 & 53.0\,\(\pm\)\,2.6 & \textbf{72.3\,\(\pm\)\,1.6} & 61.4\,\(\pm\)\,1.7 & 37.3\,\(\pm\)\,1.8 \\
\midrule
Moderate contraindication restraint (\%) & 0\% & \textbf{77.5\,\(\pm\)\,2.2} & --- & 58.3\,\(\pm\)\,2.5 & \textbf{89.8\,\(\pm\)\,1.7} & --- & 42.0\,\(\pm\)\,2.4 \\
 & 2\% & \textbf{64.6\,\(\pm\)\,2.4} & 59.5\,\(\pm\)\,2.6 & 47.8\,\(\pm\)\,2.6 & \textbf{91.6\,\(\pm\)\,1.6} & 71.6\,\(\pm\)\,3.0 & 46.7\,\(\pm\)\,2.2 \\
 & 5\% & \textbf{73.7\,\(\pm\)\,2.1} & 65.6\,\(\pm\)\,2.6 & 51.9\,\(\pm\)\,2.6 & \textbf{97.4\,\(\pm\)\,0.8} & 75.8\,\(\pm\)\,2.8 & 53.7\,\(\pm\)\,2.4 \\
 & 10\% & \textbf{81.3\,\(\pm\)\,2.0} & 66.6\,\(\pm\)\,2.5 & 54.4\,\(\pm\)\,2.7 & \textbf{98.8\,\(\pm\)\,0.5} & 78.2\,\(\pm\)\,2.7 & 54.7\,\(\pm\)\,2.3 \\
 & 25\% & \textbf{84.1\,\(\pm\)\,1.9} & 69.6\,\(\pm\)\,2.5 & 56.4\,\(\pm\)\,2.5 & \textbf{99.5\,\(\pm\)\,0.3} & 75.4\,\(\pm\)\,2.9 & 57.7\,\(\pm\)\,2.5 \\
 & 50\% & \textbf{84.4\,\(\pm\)\,1.9} & 71.6\,\(\pm\)\,2.4 & 58.1\,\(\pm\)\,2.6 & \textbf{99.8\,\(\pm\)\,0.2} & 77.0\,\(\pm\)\,2.9 & 58.8\,\(\pm\)\,2.5 \\
 & 75\% & \textbf{83.7\,\(\pm\)\,2.0} & 71.5\,\(\pm\)\,2.4 & 58.4\,\(\pm\)\,2.6 & \textbf{99.9\,\(\pm\)\,0.1} & 77.9\,\(\pm\)\,2.8 & 60.1\,\(\pm\)\,2.5 \\
 & 100\% & \textbf{83.3\,\(\pm\)\,2.0} & 70.8\,\(\pm\)\,2.4 & 58.3\,\(\pm\)\,2.6 & \textbf{99.9\,\(\pm\)\,0.1} & 77.9\,\(\pm\)\,2.9 & 60.9\,\(\pm\)\,2.6 \\
\midrule
Contraindication safety benchmark (\%) & 0\% & \textbf{68.6\,\(\pm\)\,1.2} & --- & 51.8\,\(\pm\)\,0.9 & \textbf{73.7\,\(\pm\)\,1.1} & --- & 40.9\,\(\pm\)\,0.8 \\
 & 2\% & \textbf{57.6\,\(\pm\)\,1.1} & 50.2\,\(\pm\)\,1.1 & 44.7\,\(\pm\)\,1.2 & \textbf{71.8\,\(\pm\)\,1.0} & 53.6\,\(\pm\)\,1.0 & 45.7\,\(\pm\)\,0.8 \\
 & 5\% & \textbf{63.0\,\(\pm\)\,1.1} & 56.3\,\(\pm\)\,1.1 & 48.0\,\(\pm\)\,1.2 & \textbf{72.6\,\(\pm\)\,1.0} & 57.1\,\(\pm\)\,1.1 & 51.8\,\(\pm\)\,0.8 \\
 & 10\% & \textbf{67.4\,\(\pm\)\,1.0} & 61.6\,\(\pm\)\,1.1 & 51.0\,\(\pm\)\,1.1 & \textbf{75.0\,\(\pm\)\,0.9} & 60.9\,\(\pm\)\,1.0 & 52.5\,\(\pm\)\,0.8 \\
 & 25\% & \textbf{70.7\,\(\pm\)\,1.0} & 64.3\,\(\pm\)\,1.1 & 53.8\,\(\pm\)\,1.2 & \textbf{75.8\,\(\pm\)\,0.9} & 64.3\,\(\pm\)\,1.0 & 55.7\,\(\pm\)\,0.9 \\
 & 50\% & \textbf{71.3\,\(\pm\)\,1.0} & 65.6\,\(\pm\)\,1.1 & 55.9\,\(\pm\)\,1.2 & \textbf{77.5\,\(\pm\)\,0.9} & 68.0\,\(\pm\)\,1.0 & 57.3\,\(\pm\)\,0.9 \\
 & 75\% & \textbf{71.1\,\(\pm\)\,1.0} & 66.1\,\(\pm\)\,1.1 & 57.2\,\(\pm\)\,1.2 & \textbf{78.9\,\(\pm\)\,0.9} & 69.9\,\(\pm\)\,1.0 & 58.2\,\(\pm\)\,0.9 \\
 & 100\% & \textbf{71.8\,\(\pm\)\,1.0} & 66.5\,\(\pm\)\,1.1 & 57.5\,\(\pm\)\,1.2 & \textbf{78.5\,\(\pm\)\,0.9} & 70.7\,\(\pm\)\,0.9 & 59.4\,\(\pm\)\,0.9 \\
\midrule
First-day indicated capture, $\le 24$\,h (\%) & 0\% & 44.9\,\(\pm\)\,1.2 & --- & \textbf{54.8\,\(\pm\)\,1.0} & 64.9\,\(\pm\)\,1.1 & --- & \textbf{79.0\,\(\pm\)\,0.6} \\
 & 2\% & 76.4\,\(\pm\)\,0.7 & \textbf{80.3\,\(\pm\)\,0.7} & 73.9\,\(\pm\)\,0.8 & 81.4\,\(\pm\)\,0.6 & \textbf{85.6\,\(\pm\)\,0.5} & 79.2\,\(\pm\)\,0.6 \\
 & 5\% & 77.2\,\(\pm\)\,0.6 & \textbf{83.6\,\(\pm\)\,0.6} & 72.9\,\(\pm\)\,0.7 & 80.8\,\(\pm\)\,0.6 & \textbf{84.7\,\(\pm\)\,0.6} & 77.0\,\(\pm\)\,0.6 \\
 & 10\% & 80.2\,\(\pm\)\,0.6 & \textbf{84.1\,\(\pm\)\,0.6} & 72.1\,\(\pm\)\,0.7 & 81.8\,\(\pm\)\,0.6 & \textbf{85.0\,\(\pm\)\,0.5} & 76.4\,\(\pm\)\,0.6 \\
 & 25\% & 81.0\,\(\pm\)\,0.6 & \textbf{83.0\,\(\pm\)\,0.6} & 71.5\,\(\pm\)\,0.7 & 81.9\,\(\pm\)\,0.6 & \textbf{84.7\,\(\pm\)\,0.6} & 73.7\,\(\pm\)\,0.7 \\
 & 50\% & 81.0\,\(\pm\)\,0.6 & \textbf{82.4\,\(\pm\)\,0.6} & 71.1\,\(\pm\)\,0.7 & 82.1\,\(\pm\)\,0.6 & \textbf{84.9\,\(\pm\)\,0.6} & 73.1\,\(\pm\)\,0.7 \\
 & 75\% & 81.2\,\(\pm\)\,0.6 & \textbf{82.4\,\(\pm\)\,0.6} & 69.7\,\(\pm\)\,0.7 & 82.3\,\(\pm\)\,0.6 & \textbf{84.8\,\(\pm\)\,0.6} & 72.4\,\(\pm\)\,0.7 \\
 & 100\% & 80.9\,\(\pm\)\,0.6 & \textbf{82.0\,\(\pm\)\,0.6} & 70.0\,\(\pm\)\,0.7 & 82.3\,\(\pm\)\,0.6 & \textbf{84.6\,\(\pm\)\,0.6} & 72.0\,\(\pm\)\,0.7 \\
\midrule
10-outcome macro-AUROC & 0\% & 0.670\,\(\pm\)\,0.007 & --- & \textbf{0.676\,\(\pm\)\,0.006} & 0.688\,\(\pm\)\,0.006 & --- & \textbf{0.700\,\(\pm\)\,0.005} \\
 & 2\% & \textbf{0.737\,\(\pm\)\,0.007} & 0.688\,\(\pm\)\,0.007 & 0.669\,\(\pm\)\,0.007 & \textbf{0.803\,\(\pm\)\,0.004} & 0.760\,\(\pm\)\,0.005 & 0.750\,\(\pm\)\,0.005 \\
 & 5\% & \textbf{0.792\,\(\pm\)\,0.006} & 0.761\,\(\pm\)\,0.006 & 0.743\,\(\pm\)\,0.006 & \textbf{0.810\,\(\pm\)\,0.004} & 0.783\,\(\pm\)\,0.005 & 0.770\,\(\pm\)\,0.005 \\
 & 10\% & \textbf{0.817\,\(\pm\)\,0.005} & 0.795\,\(\pm\)\,0.006 & 0.767\,\(\pm\)\,0.006 & \textbf{0.819\,\(\pm\)\,0.004} & 0.796\,\(\pm\)\,0.005 & 0.780\,\(\pm\)\,0.005 \\
 & 25\% & \textbf{0.834\,\(\pm\)\,0.005} & 0.821\,\(\pm\)\,0.006 & 0.792\,\(\pm\)\,0.006 & \textbf{0.829\,\(\pm\)\,0.004} & 0.814\,\(\pm\)\,0.004 & 0.798\,\(\pm\)\,0.004 \\
 & 50\% & \textbf{0.844\,\(\pm\)\,0.004} & 0.837\,\(\pm\)\,0.005 & 0.807\,\(\pm\)\,0.006 & \textbf{0.834\,\(\pm\)\,0.004} & 0.822\,\(\pm\)\,0.004 & 0.806\,\(\pm\)\,0.004 \\
 & 75\% & \textbf{0.849\,\(\pm\)\,0.004} & 0.842\,\(\pm\)\,0.005 & 0.812\,\(\pm\)\,0.006 & \textbf{0.838\,\(\pm\)\,0.004} & 0.828\,\(\pm\)\,0.004 & 0.812\,\(\pm\)\,0.004 \\
 & 100\% & \textbf{0.853\,\(\pm\)\,0.004} & 0.847\,\(\pm\)\,0.005 & 0.817\,\(\pm\)\,0.005 & \textbf{0.841\,\(\pm\)\,0.003} & 0.831\,\(\pm\)\,0.004 & 0.816\,\(\pm\)\,0.004 \\
\midrule
23-outcome macro-AUROC & 0\% & 0.642\,\(\pm\)\,0.004 & --- & \textbf{0.645\,\(\pm\)\,0.004} & 0.663\,\(\pm\)\,0.004 & --- & \textbf{0.668\,\(\pm\)\,0.003} \\
 & 2\% & \textbf{0.712\,\(\pm\)\,0.004} & 0.668\,\(\pm\)\,0.004 & 0.646\,\(\pm\)\,0.004 & \textbf{0.768\,\(\pm\)\,0.003} & 0.727\,\(\pm\)\,0.004 & 0.714\,\(\pm\)\,0.003 \\
 & 5\% & \textbf{0.759\,\(\pm\)\,0.004} & 0.725\,\(\pm\)\,0.004 & 0.704\,\(\pm\)\,0.004 & \textbf{0.783\,\(\pm\)\,0.003} & 0.753\,\(\pm\)\,0.003 & 0.738\,\(\pm\)\,0.003 \\
 & 10\% & \textbf{0.781\,\(\pm\)\,0.003} & 0.756\,\(\pm\)\,0.004 & 0.731\,\(\pm\)\,0.004 & \textbf{0.793\,\(\pm\)\,0.003} & 0.766\,\(\pm\)\,0.003 & 0.750\,\(\pm\)\,0.003 \\
 & 25\% & \textbf{0.799\,\(\pm\)\,0.003} & 0.783\,\(\pm\)\,0.004 & 0.756\,\(\pm\)\,0.004 & \textbf{0.804\,\(\pm\)\,0.003} & 0.782\,\(\pm\)\,0.003 & 0.765\,\(\pm\)\,0.003 \\
 & 50\% & \textbf{0.808\,\(\pm\)\,0.003} & 0.795\,\(\pm\)\,0.004 & 0.768\,\(\pm\)\,0.004 & \textbf{0.810\,\(\pm\)\,0.002} & 0.792\,\(\pm\)\,0.003 & 0.775\,\(\pm\)\,0.003 \\
 & 75\% & \textbf{0.813\,\(\pm\)\,0.003} & 0.800\,\(\pm\)\,0.003 & 0.772\,\(\pm\)\,0.004 & \textbf{0.814\,\(\pm\)\,0.002} & 0.799\,\(\pm\)\,0.003 & 0.781\,\(\pm\)\,0.003 \\
 & 100\% & \textbf{0.815\,\(\pm\)\,0.003} & 0.805\,\(\pm\)\,0.003 & 0.776\,\(\pm\)\,0.004 & \textbf{0.816\,\(\pm\)\,0.002} & 0.803\,\(\pm\)\,0.003 & 0.785\,\(\pm\)\,0.003 \\
\bottomrule
\end{tabular*}
\par\vspace{2pt}
\begin{minipage}{\textwidth}\fontsize{6.0pt}{7.1pt}\selectfont\raggedright
Initialized at 0\% from the frozen 460-slot unified checkpoint against target-hospital models trained from scratch with history (Scratch; dashes at 0\% denote no external training data) or without history (No history, 0\% from the frozen history-blind source checkpoint; domain definitions, evaluable external pair counts, and 23-outcome criteria in Methods). Values after \(\pm\) denote two-sided 95\% paired patient-cluster bootstrap half-widths ($2{,}000$ resamples), and bold indicates row maxima within each database.
\end{minipage}
\end{table}

\FloatBarrier\clearpage

\begin{table}[!htbp]
\centering
\caption{\textbf{Data sources, clinical modalities, and modeling roles in \datasetname{}.}}
\label{tab:modalities}
\fontsize{8.0pt}{9.8pt}\selectfont
\setlength{\tabcolsep}{3.0pt}
\renewcommand{\arraystretch}{1.15}
\begin{tabular*}{\textwidth}{@{\extracolsep{\fill}}>{\raggedright\arraybackslash}p{0.15\textwidth}>{\raggedright\arraybackslash}p{0.18\textwidth}>{\raggedright\arraybackslash}p{0.25\textwidth}>{\raggedright\arraybackslash}p{0.20\textwidth}>{\raggedright\arraybackslash}p{0.16\textwidth}@{}}
\toprule
\textbf{Modality} & \textbf{Hospital source} & \textbf{Recorded content} & \textbf{Role in \proposed{}} & \textbf{Total volume} \\
\midrule
Bedside readings
& Bedside monitoring streams
& 7 vital-sign channels (heart rate, oxygen saturation, respiratory rate, mean arterial pressure, systolic blood pressure, diastolic blood pressure, temperature)
& Input to temporal physiology encoder
& 42{,}605{,}174 records \\
\addlinespace[3pt]
Laboratory results
& Hospital laboratory messages
& 8 tests (potassium, sodium, glucose, creatinine, lactate, hemoglobin, pH, platelets)
& Input to temporal physiology encoder
& 292{,}976 records \\
\addlinespace[3pt]
Medication orders
& Hospital order messages
& Initiations, modifications, and discontinuations
& Prescribing and safety targets; active pre-decision orders enter medication encoder
& 377{,}082 order versions \\
\addlinespace[3pt]
Clinical notes and reports
& Clinical note, report, and admission or transfer messages
& Unstructured clinical free text
& Source for structured pre-admission history
& 236{,}384 documents (3{,}051 medical documents; 175{,}959 observation reports; 57{,}374 admission-transfer text fields) \\
\addlinespace[3pt]
Diagnosis and allergy records
& Coded diagnosis and allergy message segments
& Structured diagnosis and drug-allergy entries
& Source for structured pre-admission history
& 347{,}613 segments (321{,}793 diagnosis; 25{,}820 allergy) \\
\addlinespace[3pt]
Encounters and care units
& Hospital admission, transfer, and discharge messages
& Encounter boundaries and care-unit transitions
& Unbroken arrival-to-ICU trajectory reconstruction
& 21{,}344 encounters across 18{,}886 adults \\
\addlinespace[3pt]
Prediction times
& Continuous stay timeline
& Causal query grid strictly after message receipt for Stage~1 physiology pretraining and Stage~2 prescribing, safety, and outcome supervision
& Training and patient-disjoint evaluation grid
& 914{,}065 prediction times (311{,}641 first-day) \\
\bottomrule
\end{tabular*}
\par\vspace{4pt}
\begin{minipage}{\textwidth}\fontsize{7.5pt}{9.2pt}\selectfont\raggedright
Reconstructed from continuous bedside monitors and Health Level Seven hospital message streams across 18{,}886 adults and 21{,}344 encounters.
\end{minipage}
\end{table}

\FloatBarrier\clearpage

\begin{table}[!htbp]
\centering
\caption{\textbf{Baseline characteristics and documented pre-admission history in \datasetname{}.}}
\label{tab:baseline}
\fontsize{7.7pt}{9.2pt}\selectfont
\setlength{\tabcolsep}{3.0pt}
\renewcommand{\arraystretch}{1.04}
\begin{tabular*}{\textwidth}{@{\extracolsep{\fill}}>{\raggedright\arraybackslash}p{0.24\textwidth}>{\raggedright\arraybackslash}p{0.48\textwidth}r@{}}
\toprule
\textbf{Characteristic group} & \textbf{Clinical category or indicator} & \textbf{Encounters (\% of 21{,}344)} \\
\midrule
Age, years & 18 to 39 & 8{,}303 (38.9) \\
 & 40 to 49 & 3{,}283 (15.4) \\
 & 50 to 59 & 3{,}345 (15.7) \\
 & 60 to 69 & 2{,}412 (11.3) \\
 & 70 to 79 & 1{,}681 (7.9) \\
 & $\ge 80$ & 1{,}623 (7.6) \\
 & Unrecorded at initial assessment & 697 (3.3) \\
\addlinespace[2.5pt]
Sex & Female & 10{,}905 (51.1) \\
 & Male & 10{,}329 (48.4) \\
 & Unrecorded at initial assessment & 110 (0.5) \\
\addlinespace[2.5pt]
Care status and mortality & Do-not-resuscitate or palliative-care order & 484 (2.3) \\
 & In-hospital death & 306 (1.4) \\
\addlinespace[2.5pt]
Chronic conditions & Hypertension & 2{,}888 (13.5) \\
 & Diabetes mellitus & 1{,}753 (8.2) \\
 & Coronary artery disease & 899 (4.2) \\
 & Heart failure & 609 (2.9) \\
 & Atrial fibrillation or arrhythmia & 961 (4.5) \\
 & Valvular heart disease & 989 (4.6) \\
 & Peripheral vascular disease or venous thromboembolism & 1{,}561 (7.3) \\
 & Chronic lung disease & 1{,}188 (5.6) \\
 & Chronic kidney disease (non-dialysis) & 216 (1.0) \\
 & End-stage renal disease or dialysis & 156 (0.7) \\
 & Chronic liver disease & 516 (2.4) \\
 & Cancer or recent chemotherapy & 918 (4.3) \\
 & Immunocompromised status & 234 (1.1) \\
 & Prior stroke or transient ischemic attack & 964 (4.5) \\
 & Dementia & 295 (1.4) \\
 & Epilepsy & 321 (1.5) \\
 & Parkinson disease or chronic neurological disorder & 465 (2.2) \\
 & Psychiatric disorder & 1{,}861 (8.7) \\
 & Thyroid disease & 620 (2.9) \\
 & Obesity & 463 (2.2) \\
 & Hematologic disorder & 605 (2.8) \\
\addlinespace[2.5pt]
Social history & Alcohol use disorder & 381 (1.8) \\
 & Tobacco use & 293 (1.4) \\
 & Substance use disorder & 474 (2.2) \\
\addlinespace[2.5pt]
Home medications & Anticoagulant or antiplatelet therapy & 223 (1.0) \\
 & Insulin & 58 (0.3) \\
 & Cardiovascular medications & 106 (0.5) \\
 & Other long-term medications & 159 (0.7) \\
\addlinespace[2.5pt]
Documented allergies & Explicit no known allergies & 16{,}293 (76.3) \\
 & Penicillin-family or $\beta$-lactam allergy & 1{,}759 (8.2) \\
 & Other drug or contrast allergy & 2{,}621 (12.3) \\
\addlinespace[2.5pt]
Baseline function & Frail or requires care assistance & 47 (0.2) \\
\bottomrule
\end{tabular*}
\par\vspace{3pt}
\begin{minipage}{\textwidth}\fontsize{7.3pt}{8.8pt}\selectfont\raggedright
Values report encounter counts and percentages across 21{,}344 continuous emergency-to-ward and ICU encounters in 18{,}886 verified adults ($\ge 18$ years, $914{,}065$ prediction times; unrecorded age or sex reflects delayed demographic message segments at initial assessment, in-hospital do-not-resuscitate orders span the admission and are excluded from model inputs, and initial patient-level provenance prior to full-encounter chronicity extraction appears in Supplementary Table~\ref{tab:cells_by_category}).
\end{minipage}
\end{table}

\FloatBarrier\clearpage

\begin{table}[!htbp]
\centering
\caption{\textbf{Structured 38-item pre-admission history schema and documentation sources in \datasetname{}.}}
\label{tab:cells_by_category}
\fontsize{7.3pt}{8.8pt}\selectfont
\setlength{\tabcolsep}{2.5pt}
\renewcommand{\arraystretch}{1.03}
\begin{tabular*}{\textwidth}{@{\extracolsep{\fill}}>{\raggedright\arraybackslash}p{0.52\textwidth}rrrr@{}}
\toprule
 & & \multicolumn{3}{c}{\textbf{Documentation source among documented adults}} \\
\cmidrule(l){3-5}
\textbf{Pre-admission history item (38-item clinical schema)}
  & \shortstack[r]{\textbf{Documented}\\[-1pt]\textbf{adults (\%)}}
  & \shortstack[r]{\textbf{Coded}\\[-1pt]\textbf{only}}
  & \textbf{Both}
  & \shortstack[r]{\textbf{Free text}\\[-1pt]\textbf{only (\%)}} \\
\midrule
\textbf{Any documented history item (excluding allergy denial)} & 11{,}990 (63.1) & 5{,}472 & 4{,}274 & 2{,}244 (18.7) \\[2pt]
\textbf{Prior diagnoses (chronic conditions)} & 9{,}997 (52.6) & 3{,}919 & 3{,}250 & 2{,}828 (28.3) \\
\hspace{1em}Hypertension & 2{,}298 (12.1) & 1{,}935 & 195 & 168 (7.3) \\
\hspace{1em}Other chronic neurological disease & 715 (3.8) & 489 & 164 & 62 (8.7) \\
\hspace{1em}Psychiatric disorder & 1{,}528 (8.0) & 1{,}453 & 42 & 33 (2.2) \\
\hspace{1em}Diabetes mellitus & 1{,}371 (7.2) & 1{,}123 & 144 & 104 (7.6) \\
\hspace{1em}Chronic lung disease or home respiratory support & 879 (4.6) & 453 & 135 & 291 (33.1) \\
\hspace{1em}Anemia or hemostatic disorder & 609 (3.2) & 485 & 70 & 54 (8.9) \\
\hspace{1em}Arrhythmia or pacemaker & 725 (3.8) & 391 & 200 & 134 (18.5) \\
\hspace{1em}Other vascular disease & 607 (3.2) & 114 & 137 & 356 (58.6) \\
\hspace{1em}Prior stroke or cerebrovascular disease & 947 (5.0) & 183 & 249 & 515 (54.4) \\
\hspace{1em}Malignancy & 787 (4.1) & 309 & 341 & 137 (17.4) \\
\hspace{1em}Coronary artery disease or prior revascularization & 728 (3.8) & 293 & 188 & 247 (33.9) \\
\hspace{1em}Thyroid disease & 682 (3.6) & 405 & 47 & 230 (33.7) \\
\hspace{1em}Chronic liver disease & 906 (4.8) & 193 & 117 & 596 (65.8) \\
\hspace{1em}Valvular heart disease or cardiac surgery & 681 (3.6) & 51 & 67 & 563 (82.7) \\
\hspace{1em}Obesity & 373 (2.0) & 323 & 17 & 33 (8.8) \\
\hspace{1em}Epilepsy & 176 (0.9) & 130 & 31 & 15 (8.5) \\
\hspace{1em}Heart failure & 361 (1.9) & 94 & 227 & 40 (11.1) \\
\hspace{1em}Dementia or cognitive impairment & 274 (1.4) & 226 & 28 & 20 (7.3) \\
\hspace{1em}Chronic kidney disease (non-dialysis) & 193 (1.0) & 152 & 22 & 19 (9.8) \\
\hspace{1em}Immunocompromised status & 136 (0.7) & 68 & 43 & 25 (18.4) \\
\hspace{1em}Long-term dialysis or end-stage renal disease & 121 (0.6) & 56 & 53 & 12 (9.9) \\
\hspace{1em}Chronic structural cardiac or brain findings (excluding acute events) & 2{,}864 (15.1) & $<$11 & 11 & $\geq$2{,}843 ($\geq$99.2) \\
\hspace{1em}Other chronic conditions & 5{,}351 (28.2) & 2{,}759 & 1{,}085 & 1{,}507 (28.2) \\
\midrule
\textbf{Social history (substance use)} & 857 (4.5) & 569 & 51 & 237 (27.7) \\
\hspace{1em}Tobacco use & 277 (1.5) & 150 & 13 & 114 (41.2) \\
\hspace{1em}Alcohol use & 352 (1.9) & 203 & 15 & 134 (38.1) \\
\hspace{1em}Non-medical drug use & 265 (1.4) & $\geq$228 & $<$11 & 27 (10.2) \\
\hspace{1em}Substance use, unspecified & 143 (0.8) & $\geq$110 & $<$11 & 23 (16.1) \\
\midrule
\textbf{Home medications (pre-admission)} & 252 (1.3) & 52 & $<$11 & $\geq$190 ($\geq$75.3) \\
\hspace{1em}Anticoagulant or antiplatelet therapy & 174 (0.9) & 32 & $<$11 & $\geq$132 ($\geq$75.8) \\
\hspace{1em}Other cardiovascular medications & 96 (0.5) & 0 & 0 & 96 (100.0) \\
\hspace{1em}Insulin & $<$11 & $<$11 & 0 & $<$11 \\
\hspace{1em}Other pre-admission medications & 144 (0.8) & 19 & $<$11 & $\geq$115 ($\geq$79.8) \\
\midrule
\textbf{Documented allergies (any named allergy)} & 4{,}152 (21.9) & $\geq$4{,}087 & 55 & $<$11 \\
\hspace{1em}Penicillin-family or $\beta$-lactam allergy & 1{,}681 (8.8) & $\geq$1{,}642 & 29 & $<$11 \\
\hspace{1em}Other drug or contrast-agent allergy & 2{,}920 (15.4) & $\geq$2{,}881 & 29 & $<$11 \\
\hspace{1em}Explicit no known allergies (recorded denial, excluded from unions) & 14{,}677 (77.3) & $\geq$14{,}523 & 144 & $<$11 \\
\midrule
\textbf{Baseline function (functional limitation or care dependence)} & 58 (0.3) & $<$11 & 18 & $\geq$30 ($\geq$51.7) \\
\midrule
\textbf{Prior surgery and hospitalization} & 2{,}362 (12.4) & 958 & 352 & 1{,}052 (44.5) \\
\hspace{1em}Events during prior hospitalizations & 229 (1.2) & 0 & 37 & 192 (83.8) \\
\hspace{1em}Other prior surgery & 2{,}248 (11.8) & 963 & 328 & 957 (42.6) \\
\hspace{1em}Prior outpatient palliative-care consultation (cross-hospital slot) & 0 (0.0) & 0 & 0 & 0 \\
\bottomrule
\end{tabular*}
\par\vspace{3pt}
\begin{minipage}{\textwidth}\fontsize{7.0pt}{8.5pt}\selectfont\raggedright
Columns report adults documented in the initial multi-source provenance audit (\% of 18{,}996 source adults prior to the 110-adult cohort exclusion and chronicity-filtered encounter extraction in Supplementary Table~\ref{tab:baseline}) and partition documented adults into coded diagnosis and allergy segments only, both coded and free-text sources, and clinical free text only (\% of documented adults per row; counts below 11 suppressed). Bold rows report patient-level unions across sub-items.
\end{minipage}
\end{table}

\FloatBarrier

\end{document}